\documentclass[10pt,twocolumn,letterpaper]{article}

\usepackage{cvpr}              % To produce the CAMERA-READY version

\usepackage{xcolor}
\usepackage{tikz}
\usepackage{booktabs,multirow,makecell,nicematrix,amssymb,pifont}
\usepackage[table]{xcolor}

\definecolor{targetcolor}{HTML}{F5CFE5}
\definecolor{actorcolor}{HTML}{A9C5E9}
\definecolor{relationcolor}{HTML}{D39BE4}
\definecolor{proposalcolor}{HTML}{F5C3A9}
\definecolor{goalcolor}{HTML}{BFBFBF}

\DeclareRobustCommand{\tokenlabel}[2]{%
  \tikz[baseline=(word.base)]{
    \node[
      draw=none,
      fill=#1!60,
      rounded corners=2pt,
      inner xsep=2pt,
      inner ysep=0.5pt
    ] (word) {\strut{#2}};
  }%
}

\AtBeginDocument{%
  \setlength{\abovedisplayskip}{5pt}
  \setlength{\belowdisplayskip}{5pt}
  \setlength{\abovedisplayshortskip}{3pt}
  \setlength{\belowdisplayshortskip}{3pt}
}

\definecolor{interpc}{RGB}{31,119,180}
\definecolor{extrapc}{RGB}{230,85,13}

\definecolor{cvprblue}{rgb}{0.21,0.49,0.74}
\usepackage[pagebackref,breaklinks,colorlinks,allcolors=cvprblue]{hyperref}

\def\confName{CVPR}
\def\confYear{2027}

\title{GRAM: Geometric Relational Action Model for Robotic Manipulation}

\author{
Yingji Zhong\textsuperscript{1} \quad
Xiaoji Zheng\textsuperscript{2} \quad
Xiaoyang Guo\textsuperscript{2} \quad
Xiaoyu Yue\textsuperscript{2} \quad
Jiawang Bai\textsuperscript{2}
\\[2pt]
Jiacheng Wei\textsuperscript{2} \quad
Yixiao Ge\textsuperscript{2} \quad
Dan Xu\textsuperscript{1}
\\[3pt]
\textsuperscript{1}HKUST
\qquad
\textsuperscript{2}XPENG Robotics
\vspace{-2mm}
}

\begin{document}
% \maketitle
\twocolumn[{%
\renewcommand\twocolumn[1][]{#1}%
\maketitle
\begin{center}
    \centering
    \vspace{-12pt}
    \includegraphics[width=0.99\textwidth]{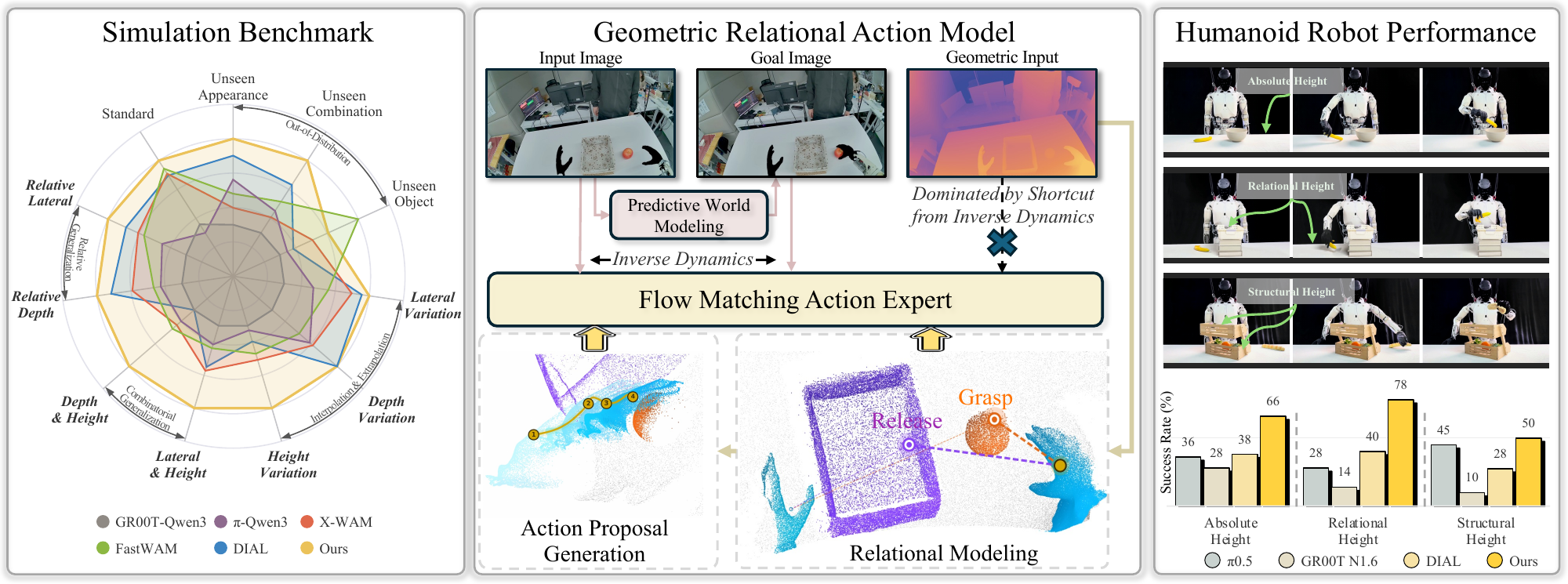}
    \vspace{-8pt}
    \captionof{figure}{ 
    \textbf{Overview.} We propose the Geometric Relational Action Model (GRAM), which explicitly models geometric relations between task-relevant entities for the action expert, rather than directly conditioning it on geometric features. This mitigates shortcut learning induced by visual-goal conditioning, enabling effective use of both world modeling and geometric information. We also introduce RoboCasa-Geom, a benchmark built on RoboCasa GR1 Tabletop to systematically evaluate spatial generalization. GRAM demonstrates strong spatial generalization in simulation and superior real-world humanoid performance under variations in absolute, relational, and structural height.
    }\vspace{-2pt}\label{fig:teaser}
\end{center}
}]

\begin{abstract}

Recent Vision-Language-Action models have achieved strong robotic manipulation performance by predicting future visual goals to guide action generation through inverse dynamics. However, we find that policies learn shortcuts from visual-goal conditioning that limit spatial generalization, and these shortcuts continue to dominate even when additional geometric information is provided.
To address this limitation, we propose a Geometric Relational Action Model (GRAM), a unified model that integrates geometric perception, relational modeling, and action proposal generation. Building on geometric features, GRAM explicitly decouples the modeling of task-relevant geometry for interacting entities and constructs relations between them. These relational representations are then decoded into action proposals to guide action generation. This design effectively mitigates shortcut learning, enabling the policy to adaptively exploit both visual world modeling and geometric reasoning. We further introduce RoboCasa-Geom to systematically evaluate spatial generalization, including interpolation and extrapolation as well as combinatorial and relational generalization, with controlled variations in lateral position, depth, and height. GRAM achieves leading performance on the RoboCasa GR1 Tabletop benchmark, its out-of-distribution variants, and RoboCasa-Geom. Experiments on a real-world IRON humanoid robot further demonstrate its effectiveness in spatial reasoning. The project page is available \href{https://xpeng-robotics.github.io/gram/}{here}. 
\end{abstract}    
\vspace{-3pt}
\section{Introduction}
\label{sec:intro}

Recent Vision-Language-Action models (VLAs)~\cite{brohan2023rt,kim2024openvla,bjorck2025gr00t,intelligence2025pi_,intelligence2025pi,intelligence2026pi} have enabled robots to perform a wide range of manipulation tasks across diverse environments. In parallel, World Action Models (WAMs) and related video-action approaches~\cite{cheang2024gr,shen2026videovla,pai2025mimic,ye2026world,li2026causal} couple future visual prediction with action generation, demonstrating the potential of world modeling for robot control. Sharing this predictive perspective, recent VLAs~\cite{zhao2025cot,zhong2026flowvla,chen2026dial,intelligence2026pi} incorporate predicted visual goals in image or latent space to guide action generation, with inverse dynamics providing a bridge between visual-goal prediction and motor control.

However, we find that visual-goal prediction introduces a learning shortcut that limits spatial generalization. Policies become dependent on predictive cues from world modeling in 2D space, without sufficiently exploiting the geometric reasoning required for manipulation. This dependence limits their ability to handle novel spatial configurations that require adapting their actions in 3D space. Simply augmenting these policies with geometric inputs does not resolve the problem, as they continue to rely on visual-goal shortcuts rather than utilize the additional geometric information. We hypothesize that decoding actions from predicted visual goals and observation through inverse dynamics provides an easier optimization path, compared to extracting task-relevant geometric relations from 3D inputs and translating them into actions. Consequently, these more easily learned shortcuts continue to dominate action generation, as shown in Fig.~\ref{fig:shortcut}. This inspires us to structure geometric information in a more readily usable form, enabling policies to adaptively exploit world modeling and geometric perception.

Manipulation requires understanding the spatial relations between task-relevant entities. Our insight is that modeling these relations can make geometric information more readily usable for action generation. Based on this insight, we propose the Geometric Relational Action Model (GRAM), a unified model that integrates geometric perception, relational modeling, and action proposal generation within a VLA framework that includes predicted visual goals~\cite{intelligence2026pi,chen2026dial}. 

\begin{figure*}[t]
  \centering
  \includegraphics[width=0.99\linewidth]{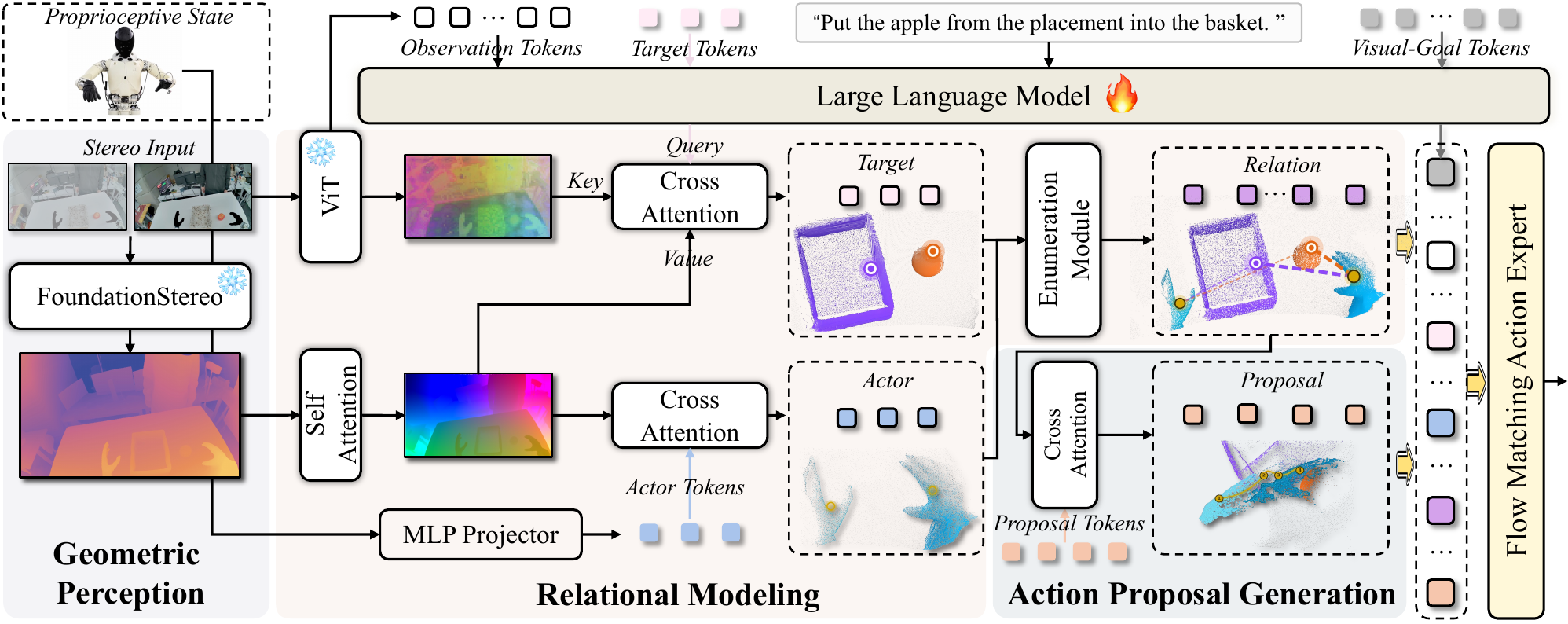}
  \vspace{-8pt}
  \caption{\textbf{Framework overview of GRAM.} GRAM builds on a VLA framework that predicts future visual latents through \tokenlabel{goalcolor}{visual-goal} tokens and incorporates geometry through three stages. \textbf{(i)} Geometric perception estimates a pointmap from stereo input by FoundationStereo~\cite{wen2025foundationstereo}. \textbf{(ii)} Relational modeling uses \tokenlabel{targetcolor}{target} tokens to localize instruction-relevant objects through semantic matching, and \tokenlabel{actorcolor}{actor} tokens derived from proprioceptive states to localize hands. Both sets of tokens retrieve features from the geometric latent space, followed by pairwise enumeration to construct \tokenlabel{relationcolor}{relation} tokens. \textbf{(iii)} Action proposal generation uses \tokenlabel{proposalcolor}{proposal} tokens to query relation tokens and generate action proposals, providing anchors for action generation. All token representations condition the flow matching action expert.
  }\vspace{-10pt}
  \label{fig:framework}
\end{figure*}

As outlined in Fig.~\ref{fig:framework}, GRAM comprises three stages: \textbf{(i)} \emph{Geometric perception} establishes a geometric latent space that supports subsequent relational modeling and action proposal generation. 
\textbf{(ii)} \emph{Relational modeling} first localizes task-relevant entities, including hands as actors and objects as targets, and extracts their geometric features. Building on a Vision-Language Model (VLM)~\cite{bai2025qwen3,bai2025qwen25vl}, beside the visual-goal tokens, GRAM introduces a set of target tokens to identify objects referenced in the instruction. Through semantic association, these tokens capture spatial information about the relevant objects, such as the object to be grasped and the container in which it should be placed, and retrieve their geometric features. 
To obtain the corresponding features for the hands, GRAM maps the proprioceptive state to a set of actor tokens, which directly query the geometric latent space. Following this decoupled modeling, an enumeration module explicitly enumerates pairwise geometric relations between actor and target tokens. 
\textbf{(iii)} \emph{Action proposal generation} bridges the gap between geometric relations and action chunk prediction. A set of proposal tokens queries the enumerated relation tokens from the previous stage and is decoded into a small set of action proposals. 
Auxiliary prediction objectives supervise the target, actor, relation, and proposal tokens at their respective stages to preserve geometric information throughout the pipeline. 

To systematically evaluate spatial generalization, we introduce RoboCasa-Geom (Fig.~\ref{fig:geombench}), a benchmark built on RoboCasa GR1 Tabletop~\cite{nasiriany2024robocasa,bjorck2025gr00t}. Through controlled variations, RoboCasa-Geom assesses whether policies can adapt their actions to novel spatial configurations. It evaluates interpolation and extrapolation along lateral, depth, and height axes, combinatorial generalization to new combinations of spatial variations, and relational generalization to unseen spatial relations between task-relevant entities.

Our contributions are summarized as: 
\begin{itemize}
    \item We propose GRAM, a unified model that integrates geometric perception, relational modeling, and action proposal generation. This design enables policies to adaptively exploit world modeling and geometric information, effectively mitigating shortcut learning in VLAs that predict visual goals.
    \item We introduce RoboCasa-Geom, a benchmark for systematically evaluating the spatial generalization capability of manipulation models. 
    \item GRAM achieves state-of-the-art performance on RoboCasa GR1 Tabletop and RoboCasa-Geom, while remaining competitive on the out-of-distribution variants. Experiments on a real-world IRON humanoid robot further demonstrate its superior robustness to spatial variations.
\end{itemize}

\section{Related Work}
\label{sec:related}

\noindent \textbf{Visual Prediction for Robotic Manipulation.}
Predictive representations have been increasingly explored for robotic manipulation. WAMs and related video-action approaches~\cite{cheang2024gr,shen2026videovla,pai2025mimic,ye2026world,li2026causal} couple future visual prediction with action generation. Related VLAs~\cite{zhao2025cot,zhong2026flowvla,chen2026dial,intelligence2026pi} predict future images or latent visual goals, connecting visual foresight to control through inverse dynamics. These approaches demonstrate the effectiveness of predictive visual representations. However, visual-goal conditioning in VLAs can induce shortcuts that limit spatial generalization even when geometric inputs are provided. GRAM mitigates this issue by modeling geometric relations and decoding them into action proposals alongside predicted visual goals.

\noindent \textbf{3D-Enhanced Vision-Language-Action Models.} With advances in 3D vision~\cite{kerbl20233d,wang2024dust3r,wang2025vggt,wang2026vggt,zhong2024cvt,zhong2025taming,cao2026vggt}, recent VLAs incorporate 3D information through point cloud features~\cite{qu2025spatialvla,pointvla,geovla,any3dvla} or geometry-enhanced visual representations~\cite{3dthinkvla,geoalign,lift3dvla,robotcentricpointmaps,han2026geometric}. They improve the availability or integration of geometric information within VLA policies. In contrast, GRAM explicitly decomposes geometry information into task-relevant actors and targets. Their geometric features are independently grounded and subsequently organized through pairwise relations before entering action generation. Thus, geometry is not merely provided as an additional representation, but is transformed into a task-relevant structured interface for action generation.

\noindent \textbf{Structured Representations for Action Generation.}
Structured representations have long been used to bridge perception and manipulation, including semantic keypoints~\cite{manuelli2019kpam,kulkarni2019unsupervised,haldar2025point}, spatially structured actions~\cite{zeng2020transporter,shridhar2022perceiver}, object-local representations~\cite{zhang2024leveraging}, and motion-centric action frames~\cite{yang2026beyond}. In contrast, GRAM explicitly structures the relations between task-relevant entities, modeling actor-target geometric relations and decoding them into action proposals before chunk-level action prediction.

\noindent \textbf{Spatial Generalization in Robotic Manipulation.}
Existing benchmarks and 3D-aware policies evaluate spatial robustness from different perspectives. LIBERO-Spatial~\cite{libero} varies spatial relationships between objects, while recent 3D-aware policies evaluate perturbations including unseen table heights, object scales, camera viewpoints, and other geometric changes~\cite{pointvla,geovla,robotcentricpointmaps,lift3dvla}. The proposed RoboCasa-Geom complements these evaluations by explicitly controlling spatial variation along lateral, depth, and height axes, and separately evaluating interpolation, extrapolation, unseen combinations of spatial variations, and unseen relations between task-relevant entities. This decomposition enables a more fine-grained analysis of the policies' spatial generalization.

\section{The Proposed Method}

In this paper, we study how to effectively incorporate geometric perception into VLAs with visual-goal prediction to mitigate shortcut learning, enabling policies to exploit both world modeling and geometric information. Fig.~\ref{fig:framework} provides an overview of GRAM, which integrates geometric perception, relational modeling, and action proposal generation. We first review VLAs with visual-goal prediction in Sec.~\ref{sec:prelim}, then present GRAM in Sec.~\ref{sec:gram} and its overall training objective in Sec.~\ref{sec:obj}.

\subsection{Preliminary}\label{sec:prelim}

Given the current observation $o_t$, a language instruction $l$, and the robot's proprioceptive state $s_t$, a VLA policy $\pi_\theta(A_t|o_t, l, s_t)$ generates an action chunk $A_t = (a_{t+1}, \ldots, a_{t+H})$ over a prediction horizon of $H$ steps. VLAs typically use a VLM to encode visual observations and language instructions into latent representations, which condition an action expert based on flow matching~\cite{lipman2022flow}. Recent VLAs further condition action generation on predicted visual goals~\cite{chen2026dial,intelligence2026pi}. Taking DIAL~\cite{chen2026dial} as an example, a Vision Transformer (ViT)~\cite{dosovitskiy2020image} encodes the current observation into features: $\mathbf{z}_t^{\mathrm{obs}} = \mathrm{ViT}(o_t)$. The LLM processes these tokens together with the instruction $l$ and visual-goal tokens $z^{\mathrm{goal}}$ to predict a visual-goal representation $\mathbf{z}_t^{\mathrm{goal}}$, supervised by the ViT features of the goal observation $o_{t+H}$: 
\begin{equation}\label{eq:loss_goal}
\mathbf{z}_t^{\mathrm{goal}} = \mathrm{LLM}(\mathbf{z}_t^{\mathrm{obs}},l,z^{\mathrm{goal}}), \mathcal{L}_{\mathrm{goal}} = \ell(\mathrm{ViT}(o_{t+H}), \mathbf{z}_t^{\mathrm{goal}}), 
\end{equation}
where $\ell$ denotes the mean squared error. The action expert then learns an inverse dynamics mapping from the observation representation $\mathbf{z}_t^{\mathrm{obs}}$ and the visual goal $\mathbf{z}_t^{\mathrm{goal}}$ to actions. 

\subsection{Geometric Relational Action Model}\label{sec:gram}
Although visual-goal prediction has substantially improved VLA performance, we find that the resulting inverse dynamics formulation can induce shortcut learning that limits spatial generalization. Even when geometric features are provided, the action expert makes limited use of them, suggesting that predictive world modeling continues to dominate action generation, as shown in Fig.~\ref{fig:shortcut}.

GRAM aims to make geometric information more readily usable by explicitly modeling geometric relations between task-relevant entities. Manipulation requires adapting actions to the relative spatial configurations of robot hands and their targets, making these relations directly relevant to action generation. As shown in Fig.~\ref{fig:framework}, GRAM comprises three stages: geometric perception, relational modeling, and action proposal generation.

\begin{figure}[t]
  \centering
  \includegraphics[width=0.99\linewidth]{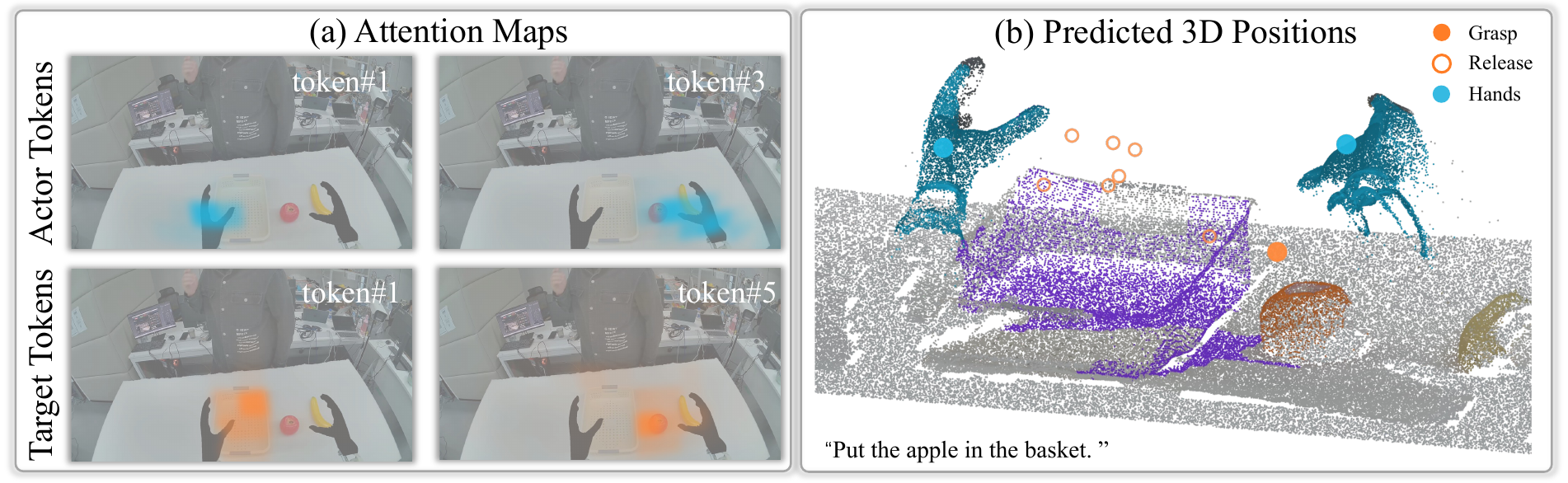}
  \vspace{-8pt}
  \caption{\textbf{Visualization results.} (a) Cross attention maps show that actor tokens can attend to hands, while target tokens can attend to objects and placement regions. (b) The actor and target representations can predict current hand positions, and hand positions at grasp and release, respectively.
  }\vspace{-11pt}
  \label{fig:attn_map}
\end{figure}

\noindent \textbf{Geometric Perception. }To obtain reliable geometric input, we leverage the stereo cameras commonly available on humanoid robots. We use FoundationStereo~\cite{wen2025foundationstereo} to estimate a depth map from the stereo images, and we back-project it
into a pointmap $p_t$ using the camera intrinsics~\cite{wang2024dust3r}. We only use stereo inputs for depth estimation. In subsequent stages, we use the right-camera image as the visual input, together with the estimated pointmap as the geometric input.

\noindent \textbf{Relational Modeling.} To model geometric relations between task-relevant entities, we first extract the geometric representation of robot hands through an actor branch, and use a target branch to extract the representation of objects to be manipulated and placement targets. The outputs from both branches are then combined through pairwise enumeration to explicitly model their geometric relations. We first encode the pointmap $p_t$ using self attention~\cite{vaswani2017attention} to form the geometric space for both branches: $\mathbf{p}_t = \mathrm{SelfAttn}(p_t)$.

For the actor branch, we use the robot's proprioceptive state $s_t$ to guide the extraction of hand-related geometric features. This state includes joint angles and end-effector poses, providing spatial cues for localizing the hands. We thus project $s_t$ into queries through a Multi-Layer Perceptron (MLP) and use cross attention to retrieve the corresponding features from the geometric latent space:
\begin{equation}\label{eq:actor}
    \mathbf{z}_t^{\mathrm{actor}} = \mathrm{CrossAttn}(q=\mathrm{MLP}(s_t), k=\mathbf{p}_t, v=\mathbf{p}_t), 
\end{equation}
where $q$, $k$, $v$ represent query, key, and value, respectively, and $\mathbf{z}_t^{\mathrm{actor}}$ consists of $N_{\mathrm{actor}}$ tokens.

For the target branch, we use semantic association to localize the objects to be manipulated and the placement targets. Although VLMs align visual and linguistic information, this alignment alone does not directly support geometric feature extraction for task-relevant entities. 
We therefore extend the LLM input in
Eq.~\eqref{eq:loss_goal} with $N_{\mathrm{target}}$ learnable target
tokens $z^{\mathrm{target}}$: 
\begin{equation}\label{eq:target}    \mathbf{z}_t^{\mathrm{goal}}, \hat{\mathbf{z}}_t^{\mathrm{target}} = \mathrm{LLM}(\mathbf{z}_t^{\mathrm{obs}},l,z^{\mathrm{goal}},z^{\mathrm{target}}). 
\end{equation}
By jointly processing the target tokens with the
instruction and observation features, the LLM integrates
the semantics of task-relevant entities into the output representation $\hat{\mathbf{z}}_t^{\mathrm{target}}$. We use this representation to localize the task-relevant entities by semantic matching, and retrieve the corresponding geometric features through cross attention:
\begin{equation}    \mathbf{z}_t^{\mathrm{target}}=\mathrm{CrossAttn}(q=\hat{\mathbf{z}}_t^{\mathrm{target}}, k=\mathbf{z}_t^{\mathrm{obs}}, v=\mathbf{p}_t). 
\end{equation}
Fig.~\ref{fig:attn_map} (a) visualizes the cross attention maps of the actor and target branches. Actor tokens focus on the hands, while target tokens focus on the relevant objects and placement regions, illustrating how the two branches localize task-relevant entities.

With the actor and target representations, we explicitly model their geometric relations by enumerating all target--actor token pairs. For the $i$-th target token and the $j$-th actor token, the enumeration module in Fig.~\ref{fig:framework} concatenates their feature difference and element-wise product, then applies an MLP to obtain a relation token: 
\begin{equation}
    \mathbf{z}_{t,(i,j)}^{\mathrm{rel}}=\mathrm{MLP}([\mathbf{z}_{t,i}^{\mathrm{target}} -\mathbf{z}_{t,j}^{\mathrm{actor}}, \mathbf{z}_{t,i}^{\mathrm{target}} \odot \mathbf{z}_{t,j}^{\mathrm{actor}}]), 
\end{equation}
where $\odot$ denotes the Hadamard product, which
captures multiplicative feature interactions and
empirically improves relation modeling. The resulting relational representation $\mathbf{z}_t^{\mathrm{rel}}$ comprises $N_{\mathrm{actor}} \times N_{\mathrm{target}}$ tokens. 

\noindent \textbf{Action Proposal Generation.} Intuitively, the spatial relations between hands and manipulation targets provide cues for estimating intermediate action targets. Decoding these relations into a small set of action proposals makes geometric information more directly usable for guiding the prediction of a full action chunk. 
Specifically, we use $N_{\mathrm{prop}}$ learnable queries
$z^{\mathrm{prop}}$ to retrieve the relational representation by cross attention: 
\begin{equation}\label{eq:prop}
    \mathbf{z}_t^{\mathrm{prop}}=\mathrm{CrossAttn}(q=z^{\mathrm{prop}},k=\mathbf{z}_t^{\mathrm{rel}},v=\mathbf{z}_t^{\mathrm{rel}}), 
\end{equation}
where $\mathbf{z}_t^{\mathrm{prop}}$ can serve as anchors for action generation. GRAM concatenates the aforementioned representations to condition the action expert: 
\begin{equation}\label{eq:action_generation}
\begin{aligned}
\mathbf{z}_t &=[
\mathbf{z}_t^{\mathrm{goal}},
 \mathbf{z}_t^{\mathrm{obs}},
 \mathbf{z}_t^{\mathrm{target}},
 \mathbf{z}_t^{\mathrm{actor}},
 \mathbf{z}_t^{\mathrm{rel}},
 \mathbf{z}_t^{\mathrm{prop}}], \\
A_t &= \mathrm{ActionExpert}
(\epsilon, s_t \mid \mathbf{z}_t),
\end{aligned}
\end{equation}
where $\epsilon$ denotes the initial noise for denoising. Our experiments demonstrate that GRAM effectively leverages both predictive world modeling and geometric reasoning. 

\subsection{Training Objective}\label{sec:obj}
We train GRAM with auxiliary objectives to ensure that its latent representations encode task-relevant geometry and provide guidance for action generation. For training trajectories with identifiable grasp and release events, we obtain $\hat{\mathbf{x}}_{\mathrm{grasp}}$ and $\hat{\mathbf{x}}_{\mathrm{release}}$ from the hand positions of the acting hand at the corresponding event times. We further define two binary masks, $m_{\mathrm{grasp}}$ and $m_{\mathrm{release}}$, which are set to one before the corresponding event and zero thereafter. The current left and right hand positions, $\hat{\mathbf{x}}_{\mathrm{left}}$ and $\hat{\mathbf{x}}_{\mathrm{right}}$, are obtained directly from the data or computed via forward kinematics. 
For simplicity, we omit the time subscript $t$ from the latent representations, and each representation is mapped to coordinates by a projection head that is omitted in the mean squared error function $\ell$.

To supervise the actor representation, we greedily match its tokens to the current hand positions. We first select the token whose predicted coordinates are closest to the right hand, then match the left hand using the remaining tokens:
\begin{equation}\label{eq:loss_actor}
\mathcal{L}_{\mathrm{actor}}
= \min_m \ell(\mathbf{z}_m^{\mathrm{actor}}, \hat{\mathbf{x}}_{\mathrm{right}})
+ \min_{n,\;n\ne m} \ell(\mathbf{z}_n^{\mathrm{actor}}, \hat{\mathbf{x}}_{\mathrm{left}}).
\end{equation}
For the target representation, we similarly match its tokens to the grasp and release positions:
\begin{equation}\label{eq:loss_target}
\begin{aligned}
\mathcal{L}_{\mathrm{target}}
={}&m_{\mathrm{grasp}} \cdot \min_i
\ell(\mathbf{z}_i^{\mathrm{target}},
\hat{\mathbf{x}}_{\mathrm{grasp}}) \\
&+m_{\mathrm{release}} \cdot \min_{j,\;j\ne i}
\ell(\mathbf{z}_j^{\mathrm{target}},
\hat{\mathbf{x}}_{\mathrm{release}}), 
\end{aligned}
\end{equation}
where the masks ensure that grasp and release targets are supervised only before their respective events occur. Fig.~\ref{fig:attn_map} (b) visualizes the resulting 3D predictions: the actor representation predicts current hand positions, while the target representation predicts hand positions at grasp and release. 
The relational representation is supervised by the displacements from the acting hand to the grasp and release targets. Taking the right hand as an example, let $m$ denote its matched actor token index from Eq.~\eqref{eq:loss_actor}, and $i$ and $j$ denote the target token indices matched to the grasp and release positions in Eq.~\eqref{eq:loss_target}, the relational loss is formulated as: 
\begin{equation}\label{eq:loss_rel}
\begin{aligned}
\mathcal{L}_{\mathrm{rel}}
={}&m_{\mathrm{grasp}} \cdot \,
\ell(\mathbf{z}_{(i,m)}^{\mathrm{rel}},
\hat{\mathbf{x}}_{\mathrm{grasp}}-\hat{\mathbf{x}}_{\mathrm{right}}) \\
&+m_{\mathrm{release}} \cdot \,
\ell(\mathbf{z}_{(j,m)}^{\mathrm{rel}},
\hat{\mathbf{x}}_{\mathrm{release}}-\hat{\mathbf{x}}_{\mathrm{right}}).
\end{aligned}
\end{equation}
We further supervise the proposal representation comprising $N_{\mathrm{prop}}$ tokens with the hand positions uniformly sampled from the ground-truth action chunk $\hat{A}$: 
\begin{equation}\label{eq:loss_prop}
\mathcal{L}_{\mathrm{prop}}
= \ell\bigl(
\mathbf{z}^{\mathrm{prop}},
\hat{A}^{\mathrm{hand}}[::H/N_{\mathrm{prop}}]
\bigr), 
\end{equation}
where $\hat{A}^{\mathrm{hand}}$ denotes the coordinates of both hands, and $[::H/N_{\mathrm{prop}}]$ denotes uniform sampling with a stride of $H/N_{\mathrm{prop}}$. 
The overall training objective of GRAM is:
\begin{equation}
\begin{aligned}
\mathcal{L}
={}&\lambda_{\mathrm{action}} \cdot \mathrm{FlowMatching}(A,\hat{A})
+\lambda_{\mathrm{goal}}\cdot \mathcal{L}_{\mathrm{goal}} \\
&+\lambda_{\mathrm{aux}}\cdot \bigl(
\mathcal{L}_{\mathrm{actor}}
+\mathcal{L}_{\mathrm{target}}
+\mathcal{L}_{\mathrm{rel}}
+\mathcal{L}_{\mathrm{prop}}\bigr), 
\end{aligned}
\end{equation}
where $\lambda_{\mathrm{action}}$, $\lambda_{\mathrm{goal}}$ and $\lambda_{\mathrm{aux}}$
control the weights of the action, visual-goal and auxiliary losses, respectively.

\section{Benchmark for Spatial Generalization}\label{sec:geombench}

\begin{figure}[t]
  \centering
  \includegraphics[width=0.99\linewidth]{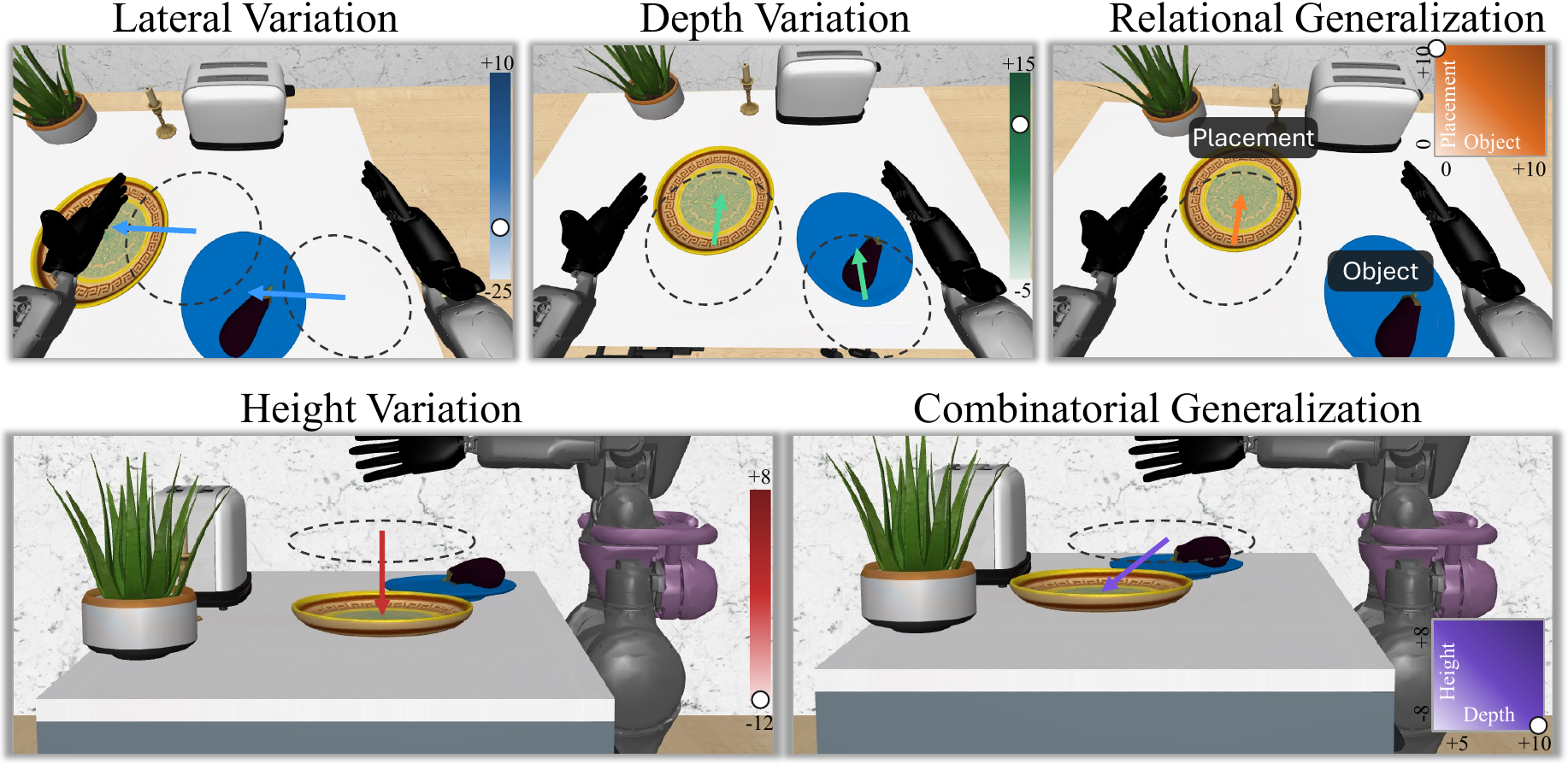}
  \vspace{-8pt}
  \caption{\textbf{Overview of RoboCasa-Geom.} It evaluates spatial generalization through interpolation and extrapolation along lateral, depth, and height axes (color bars), as well as combinatorial and relational generalization (color grids). Dashed outlines indicate the original positions of task-relevant entities.
  }\vspace{-11pt}
  \label{fig:geombench}
\end{figure}

\begin{table*}[t]
\centering
\def\VRplain{\vrule width\arrayrulewidth}
\def\VRup{\vrule width\arrayrulewidth\llap{\smash{\vrule width\arrayrulewidth
  height\dimexpr\arraystretch\ht\strutbox+\aboverulesep+\cmidrulewidth+\belowrulesep+0.5pt\relax depth0pt}}}
\let\VR\VRplain
\definecolor{bestyellow}{RGB}{255,229,148}%
\definecolor{secondgray}{RGB}{229,229,229}%
\caption{\textbf{Quantitative results of simulation experiments.} We report success rates (\%) on the official RoboCasa GR1 Tabletop benchmark, its OOD variants involving unseen setups, and the proposed RoboCasa-Geom. RoboCasa-Geom evaluates spatial generalization under variations in lateral position ($X$), depth ($Y$), and height ($Z$), as well as combinations of these variations, and changes in relative positions between task-relevant entities. Best and second-best results are highlighted in \colorbox{bestyellow}{\textbf{yellow}} and \colorbox{secondgray}{\underline{gray}}, respectively.}
\label{tab:simulation}\vspace{-3mm}
\resizebox{0.93\textwidth}{!}{%
\begin{tabular}{l!{\VR}c!{\VR}ccc!{\VR}*{8}{c}}
\toprule[1pt]
\multirow{3}{*}{Method} & \makecell{\textbf{RoboCasa} \\\textbf{GR1 Tabletop}} & \multicolumn{3}{c!{\VR}}{\textbf{Out-of-Distribution (OOD)}} & \multicolumn{8}{c}{\textbf{RoboCasa-Geom}} \\
\cmidrule(lr){2-2} \cmidrule(lr){3-5} \cmidrule(lr){6-13}
\noalign{\global\let\VR\VRup}
 & \multirow{2}{*}{\textit{Official}} & \multirow{2}{*}{\makecell{\textit{Appear-}\\\textit{ance}}} & \multirow{2}{*}{\makecell{\textit{Combi-}\\\textit{nation}}} & \multirow{2}{*}{\makecell{\textit{Object}\\\textit{Types}}} & \multicolumn{3}{c}{\textit{Interp. \& Extrap.}} & \multicolumn{3}{c}{\textit{Combinatorial}} & \multicolumn{2}{c}{\textit{Relative}} \\
\cmidrule(lr){6-8} \cmidrule(lr){9-11} \cmidrule(lr){12-13}
 & & & & & $Z$ & $Y$ & $X$ & $Z\times Y$ & $Z\times X$ & $Y\times X$ & $Y$ & $X$ \\
\noalign{\global\let\VR\VRplain}
\midrule[0.5pt]
GR00T~\cite{bjorck2025gr00t}-Qwen3 & 47.8 & 63.6 & 69.6 & 49.2 & 54.9 & 54.3 & 45.3 & 46.5 & 39.3 & 44.3 & 64.9 & 60.5 \\
$\pi$~\cite{black2024pi_0}-Qwen3 & 43.9 & 70.0 & 73.4 & 49.8 & 55.8 & 60.7 & 50.8 & 50.4 & 44.4 & 55.4 & 67.6 & 64.2 \\
FAST~\cite{pertsch2025fast}-Qwen3 & 39.0 & 58.2 & 68.1 & 43.2 & 57.3 & 55.1 & 49.7 & 49.2 & 45.4 & 49.8 & 66.7 & 63.0 \\
OFT~\cite{kim2025fine}-Qwen3 & 48.8 & 53.3 & 56.7 & 34.2 & 39.9 & 40.3 & 31.2 & 29.8 & 23.3 & 31.3 & 49.1 & 49.2 \\
SpatialVLA~\cite{qu2025spatialvla}-Qwen3 & 71.2 & 67.2 & 75.7 & 48.8 & 59.4 & 60.1 & 47.1 & \cellcolor{secondgray}\underline{52.8} & 48.4 & 49.8 & 69.4 & 63.7 \\
GR00T N1.6~\cite{bjorck2025gr00t} & 47.6 & 48.3 & 50.1 & 38.0 & 40.8 & 40.2 & 36.0 & 33.8 & 31.8 & 34.4 & 50.8 & 49.3 \\
$\pi_{0.5}$~\cite{intelligence2025pi_} & 46.8 & 47.8 & 51.4 & 30.7 & 41.1 & 39.9 & 24.3 & 35.3 & 26.6 & 29.8 & 50.4 & 44.9 \\
FastWAM~\cite{yuan2026fast} & \cellcolor{secondgray}\underline{73.3} & 68.0 & 75.0 & \cellcolor{bestyellow}\textbf{55.7} & 60.4 & 58.9 & 53.6 & 51.6 & 44.9 & 53.8 & 69.4 & 66.9 \\
X-WAM~\cite{guo2026unified} & 71.0 & 66.0 & 72.3 & 51.9 & \cellcolor{secondgray}\underline{61.6} & \cellcolor{secondgray}\underline{61.2} & 58.0 & 51.0 & \cellcolor{secondgray}\underline{50.6} & 55.0 & 71.7 & 68.2 \\
DIAL~\cite{chen2026dial} (baseline) & 70.2 & \cellcolor{secondgray}\underline{73.4} & \cellcolor{secondgray}\underline{77.9} & 50.3 & 58.0 & \cellcolor{bestyellow}\textbf{65.3} & \cellcolor{secondgray}\underline{59.9} & 47.4 & 50.1 & \cellcolor{secondgray}\underline{60.1} & \cellcolor{secondgray}\underline{74.7} & \cellcolor{secondgray}\underline{69.9} \\
\textbf{GRAM (Ours)} & \cellcolor{bestyellow}\textbf{77.0} & \cellcolor{bestyellow}\textbf{75.8} & \cellcolor{bestyellow}\textbf{82.1} & \cellcolor{secondgray}\underline{53.2} & \cellcolor{bestyellow}\textbf{71.1} & \cellcolor{bestyellow}\textbf{65.3} & \cellcolor{bestyellow}\textbf{61.3} & \cellcolor{bestyellow}\textbf{62.2} & \cellcolor{bestyellow}\textbf{61.1} & \cellcolor{bestyellow}\textbf{61.1} & \cellcolor{bestyellow}\textbf{77.1} & \cellcolor{bestyellow}\textbf{73.4} \\
\bottomrule[1pt]
\end{tabular}%
}\vspace{-3pt}

\end{table*}

To systematically evaluate spatial generalization, we introduce \textbf{RoboCasa-Geom}, built on RoboCasa GR1 Tabletop~\cite{nasiriany2024robocasa,bjorck2025gr00t} with 24 GR-1 humanoid pick-and-place and articulated tasks. As shown in Fig.~\ref{fig:geombench}, the benchmark evaluates three complementary forms of spatial generalization. All spatial displacements below are measured in centimeters. 

\noindent \textbf{Interpolation and Extrapolation.} We vary one spatial axis at a time: lateral variation $X$ over 7 levels in the range of {\footnotesize$[-25, +10]$}, depth variation $Y$ over 8 levels in {\footnotesize$[-5, +15]$}, and table height $Z$ over 10 levels in {\footnotesize$[-12, +8]$}. This gives 25 single-axis configurations per task. Relative to the task-specific training support, each configuration is categorized as interpolation or extrapolation.

\noindent\textbf{Combinatorial Generalization.}
We jointly vary two axes using
{\footnotesize
$Z\!\times\!Y=\{\pm4,\pm8\}\!\times\!\{+5,+10\}$,
$Z\!\times\!X=\{\pm4,\pm8\}\!\times\!\{\pm5,\pm10\}$, and
$Y\!\times\!X=\{+5,+10\}\!\times\!\{\pm5,\pm10\}$,
}
yielding 32 configurations per task. 
Fig.~\ref{fig:geombench} shows the combinatorial setting of  {\footnotesize$Z\!\times\!Y$}. This setting evaluates whether models can generalize under unseen combinations of spatial variations.

\noindent\textbf{Relational Generalization.} The above two settings largely preserve the relative geometry between the object and the placement target. We perturb them independently while keeping the table fixed. 
Specifically, the depth displacements of the object and the placement target take all combinations of {\footnotesize $\{0,+5,+10\}$}, and the lateral displacements take all combinations of {\footnotesize $\{0,-5,-10\}$}. Excluding the nominal configuration where both displacements are zero, this setting yields 16 configurations per task.

\noindent \textbf{Evaluation.} Some configurations are kinematically infeasible for specific tasks. Before evaluation, we therefore verify that each task can be completed under each configuration and discard those that cannot. For shifted configurations, we replay multiple training trajectories and keep a configuration only if a sufficient fraction of them succeed. This yields 1,549 test cases across the 24 tasks.

\noindent \textbf{Training Data.} We further apply controlled augmentation to the GR1 Tabletop training data, denoted as \textbf{RoboCasa-Geom-Train}. Most of the training trajectories are shifted along a single axis. It enables a more rigorous evaluation of generalization in the ablation studies, and also enhances the model's sensitivity to spatial variations.

\section{Experiments}

\subsection{Experimental Setups}

\noindent \textbf{Simulation Experiments.} We conduct simulation experiments on RoboCasa GR1 Tabletop~\cite{nasiriany2024robocasa,bjorck2025gr00t}, which provides 1,000 training trajectories for each of its 24 tasks, along with a corresponding evaluation benchmark. For comparisons with other methods, we use two training and evaluation settings. \textbf{(i)} We train all models on the official training data and evaluate them on the standard GR1 Tabletop benchmark and three out-of-distribution variants~\cite{chen2026dial}: unseen appearance (18 tasks), unseen combinations (14 tasks), and unseen object types (32 tasks). Each task is evaluated over 50 episodes. \textbf{(ii)} We train all models on a mixture of the official training data and RoboCasa-Geom-Train, and evaluate them on RoboCasa-Geom (1,549 test cases across 24 tasks). Each test case is evaluated over 10 episodes. 

\noindent \textbf{Real-World Experiments.} We conduct experiments on an IRON humanoid robot under three height-related settings: \textbf{(i)} Absolute height variation: the height of the table is changed. \textbf{(ii)} Relational height variation: the relative height between the object and the placement target is changed. \textbf{(iii)} Structural height understanding: the object must be placed inside a container at a height specified by the instruction. All models are trained on teleoperation data of roughly 60k trajectories, and each test case is evaluated over 10 trials. No fine-tuning is applied. Further details on the teleoperation data are provided in the appendix, and a large portion of the test settings assess the spatial generalization.

\noindent \textbf{Implementation Details.} We train GRAM for 80k iterations with a batch size of 256. Following DIAL~\cite{chen2026dial}, we use Qwen2.5-VL-3B~\cite{bai2025qwen25vl} as the VLM backbone. We use an input image resolution of $224\times224$ and an action chunk length of $H=16$ for simulation experiments, and $588\times336$ and $H=50$ for real-world experiments. $N_{\mathrm{actor}}$, $N_{\mathrm{target}}$, and $N_{\mathrm{prop}}$ are set to 8, 8, and 4, respectively. The loss weights $\lambda_{\mathrm{action}}$, $\lambda_{\mathrm{goal}}$, and $\lambda_{\mathrm{aux}}$ are set to 0.5, 0.5, and 0.1.

\begin{figure}[t]
  \centering
  \includegraphics[width=0.95\linewidth]{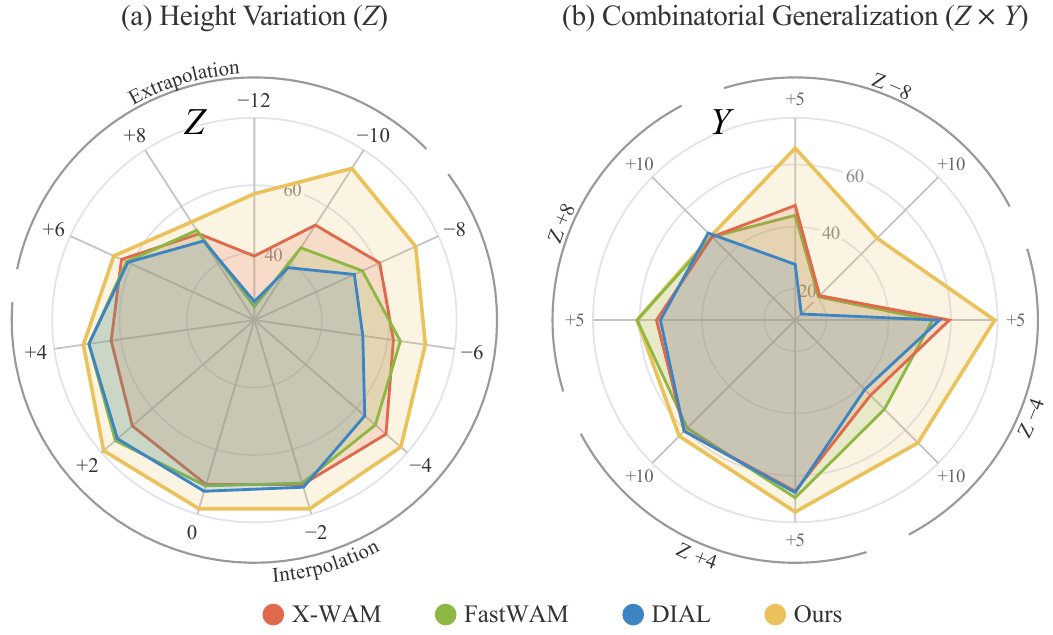}
  \vspace{-6pt}
  \caption{\textbf{Expanded results on RoboCasa-Geom.} (a) Under height variation, our method performs strongly across all evaluated heights. (b) Our method generally outperforms the compared methods under combined height and depth variations, particularly when the height is reduced.
  }\vspace{-10pt}
  \label{fig:radar_expand}
\end{figure}

\begin{table*}[t]
\centering
\def\VRplain{\vrule width\arrayrulewidth}
\def\VRup{\vrule width\arrayrulewidth\llap{\smash{\vrule width\arrayrulewidth
  height\dimexpr\arraystretch\ht\strutbox+\aboverulesep+\cmidrulewidth+\belowrulesep+0.5pt\relax depth0pt}}}
\let\VR\VRplain
\definecolor{bestyellow}{RGB}{255,229,148}%
\caption{\textbf{Quantitative results of real-world robot experiments.} The three tasks evaluate model performance on a real humanoid robot under different types of height variation. Each entry reports the number of successful trials out of 10 for each test case, while Avg reports the mean success rate (\%). We report two metrics for Task 3: one measures successful placement in the shelf regardless of tier, and the other measures placement on the tier specified by the instruction. See Fig.~\ref{fig:vis_tasks} for task details and the demo page for video demonstration. }\vspace{-2mm}
\label{tab:real_robot}
\setlength{\tabcolsep}{4pt}
\renewcommand{\arraystretch}{1.05}
\resizebox{\textwidth}{!}{%
\begin{tabular}{l!{\VR}*{6}{c}!{\VR}*{6}{c}!{\VR}*{5}{c}}
\toprule[1pt]
\multirow{3}{*}{Method} & \multicolumn{6}{c!{\VR}}{\textbf{Absolute Height (Task 1)}} & \multicolumn{6}{c!{\VR}}{\textbf{Relational Height (Task 2)}} & \multicolumn{5}{c}{\textbf{Structural Height (Task 3)}} \\
\cmidrule(lr){2-7} \cmidrule(lr){8-13} \cmidrule(lr){14-18}
\noalign{\global\let\VR\VRup}
 & \multirow{2}{*}{88 cm} & \multirow{2}{*}{90 cm} & \multirow{2}{*}{92 cm} & \multirow{2}{*}{94 cm} & \multirow{2}{*}{96 cm} & Avg & \multicolumn{2}{c}{Object} & \multicolumn{3}{c}{Placement} & Avg & \multicolumn{2}{c}{Top Tier} & \multicolumn{2}{c}{Bottom Tier} & Avg \\
\cmidrule(lr){8-9} \cmidrule(lr){10-12} \cmidrule(lr){14-15} \cmidrule(lr){16-17}
 & & & & & & (\%) & 1 Book & 2 Books & 1 Book & 2 Books & 3 Books & (\%) & In Shelf & Correct Tier & In Shelf & Correct Tier & (\%) \\
\noalign{\global\let\VR\VRplain}
\midrule[0.5pt]
$\pi_{0.5}$~\cite{intelligence2025pi_} & \cellcolor{bestyellow}\textbf{3/10} & 3/10 & 5/10 & 4/10 & 3/10 & 36.0 & 5/10 & 0/10 & 3/10 & 4/10 & 2/10 & 28.0 & 4/10 & \cellcolor{bestyellow}\textbf{4/10} & 5/10 & \cellcolor{bestyellow}\textbf{5/10} & 45.0 \\
GR00T N1.6~\cite{bjorck2025gr00t} & 0/10 & 0/10 & 2/10 & 5/10 & 7/10 & 28.0 & 1/10 & 3/10 & 1/10 & 1/10 & 1/10 & 14.0 & 1/10 & 1/10 & 2/10 & 0/10 & 10.0 \\
DIAL~\cite{chen2026dial} (baseline) & 0/10 & 1/10 & 4/10 & 4/10 & \cellcolor{bestyellow}\textbf{10/10} & 38.0 & 5/10 & 3/10 & 6/10 & 4/10 & 2/10 & 40.0 & 4/10 & 3/10 & 4/10 & 0/10 & 27.5 \\
\textbf{GRAM (Ours)} & \cellcolor{bestyellow}\textbf{3/10} & \cellcolor{bestyellow}\textbf{8/10} & \cellcolor{bestyellow}\textbf{7/10} & \cellcolor{bestyellow}\textbf{6/10} & 9/10 & \cellcolor{bestyellow}\textbf{66.0} & \cellcolor{bestyellow}\textbf{8/10} & \cellcolor{bestyellow}\textbf{7/10} & \cellcolor{bestyellow}\textbf{9/10} & \cellcolor{bestyellow}\textbf{10/10} & \cellcolor{bestyellow}\textbf{5/10} & \cellcolor{bestyellow}\textbf{78.0} & \cellcolor{bestyellow}\textbf{5/10} & \cellcolor{bestyellow}\textbf{4/10} & \cellcolor{bestyellow}\textbf{6/10} & \cellcolor{bestyellow}\textbf{5/10} & \cellcolor{bestyellow}\textbf{50.0} \\
\bottomrule[1pt]
\end{tabular}%
}\vspace{-2pt}
\end{table*}

\begin{figure*}[t]
  \centering
  \includegraphics[width=0.99\linewidth]{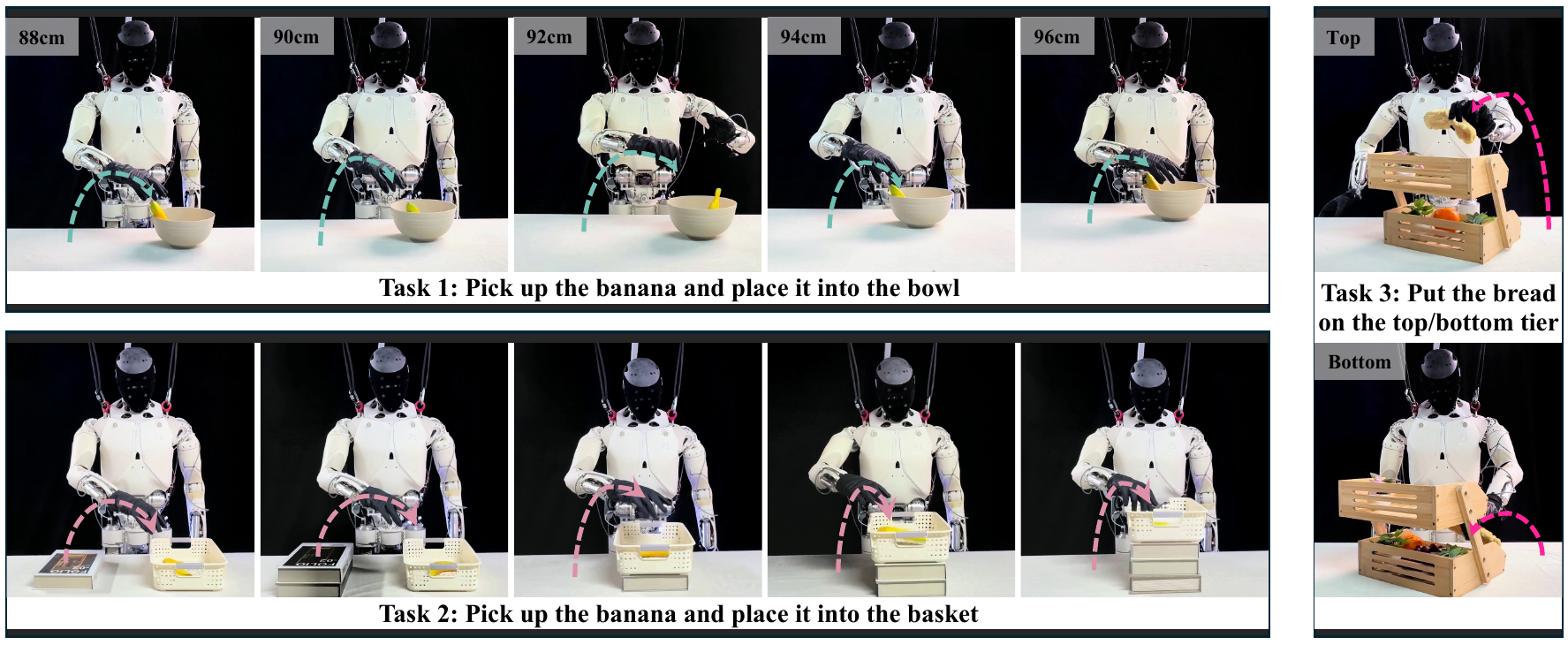}
  \vspace{-11pt}
  \caption{\textbf{Real-world robot experiments.} Task 1 evaluates performance under absolute height variations by varying table height. Task 2 evaluates performance under relational height variations by stacking different numbers of books beneath the object or placement target. Task 3 evaluates structural height understanding, requiring the robot to place the object into a container at the height specified by instruction.
  }\vspace{-10pt}
  \label{fig:vis_tasks}
\end{figure*}

\begin{figure}[t]
  \centering
  \includegraphics[width=0.95\linewidth]{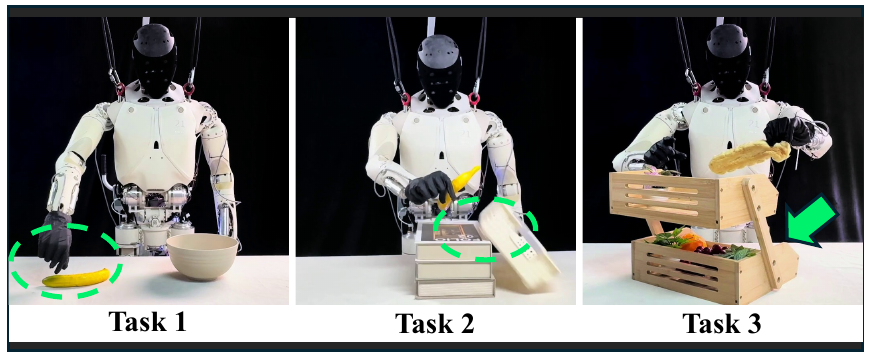}
  \vspace{-11pt}
  \caption{\textbf{Common failure modes.} Task 1: the robot fails to grasp the object at low table heights. Task 2: the robot knocks over the raised placement container. Task 3: the robot grasps the object but fails to place it on the instructed tier of the shelf. 
  }\vspace{-13pt}
  \label{fig:dial_failure}
\end{figure}

\subsection{Main Comparisons}

\noindent \textbf{Simulation Evaluation.} Following DIAL~\cite{chen2026dial}, we compare GRAM with GR00T~\cite{bjorck2025gr00t}, $\pi$~\cite{black2024pi_0}, FAST~\cite{pertsch2025fast}, and OFT~\cite{kim2025fine}, with the VLM backbones replaced by Qwen3-VL~\cite{bai2025qwen3}. We also evaluate SpatialVLA~\cite{qu2025spatialvla} using the same VLM backbone, with the same geometric input as GRAM. We also compare with GR00T N1.6~\cite{bjorck2025gr00t} and $\pi_{0.5}$~\cite{intelligence2025pi_}, initialized from their pretrained checkpoints, as well as the world action models FastWAM~\cite{yuan2026fast} and X-WAM~\cite{guo2026unified}. X-WAM additionally uses auxiliary geometric supervision from ground-truth simulator depth. Except for results taken directly from DIAL~\cite{chen2026dial}, we train and evaluate the five Qwen3-VL variants using the StarVLA~\cite{ye2026starvla} implementation, and the official codebases for the remaining methods. 
As shown in Tab.~\ref{tab:simulation}, GRAM achieves the highest success rates on the official benchmark, and competitive results on the OOD variants. On RoboCasa-Geom, GRAM achieves the best performance across all eight evaluation categories, with the largest gains in settings involving height variations. In particular, it surpasses the second-best method by roughly 10\% on {\footnotesize $Z$}, {\footnotesize $Z\times Y$} and {\footnotesize $Z\times X$}. 
Fig.~\ref{fig:radar_expand} provides expanded results of the performance reported in Tab.~\ref{tab:simulation} for selected methods, under individual $Z$ variations and {\footnotesize $Z\times Y$} combinations. 
Together, these results demonstrate GRAM's strong performance on different setups. 

\noindent \textbf{Real-World Evaluation.} 
We conduct three sets of real-world robot experiments as shown in Fig.~\ref{fig:vis_tasks}, to evaluate performance under absolute and relational height variations and assess structural height understanding. 
These tasks are challenging, with common failure modes across models illustrated in Fig.~\ref{fig:dial_failure}. 
As shown in Tab.~\ref{tab:real_robot}, GRAM performs best overall under absolute height variations, particularly at lower table heights, and demonstrates a substantial advantage under relational height variations, especially when the placement target is raised. 
For structural height understanding, when GRAM
successfully places an object in the shelf,
it selects the instructed tier in most cases. 
In contrast, DIAL sometimes places objects in the shelf but consistently fails to reach the bottom tier when instructed. 
These results suggest that GRAM better associates
language instructions with geometry. 
$\pi_{0.5}$ also performs strongly on this task, potentially benefiting from instruction-following capabilities inherited from the pre-trained checkpoints.

\begin{figure}[t]
  \centering
  \includegraphics[width=0.99\linewidth]{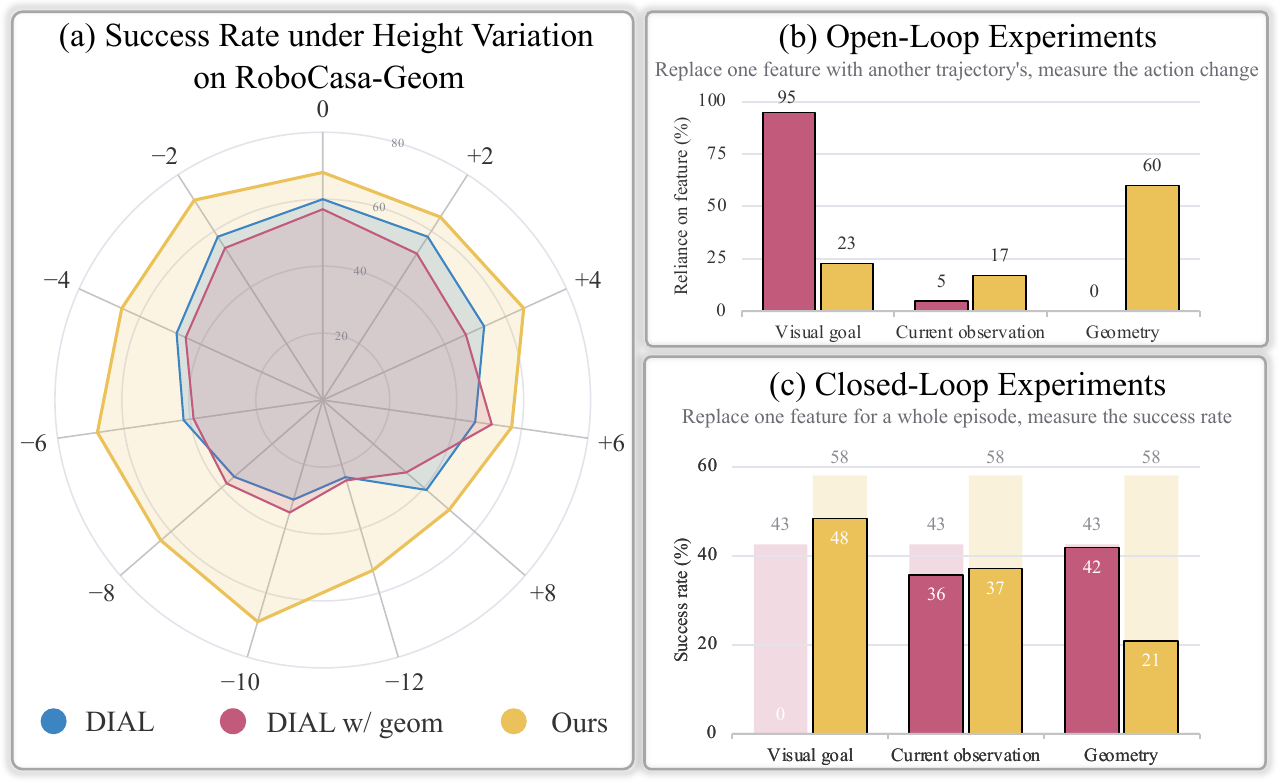}
  \vspace{-8pt}
  \caption{\textbf{Shortcut analysis.} (a) Concatenating geometry features to DIAL (DIAL w/ geom) brings limited gain. (b, c) probe the reliance on each feature by replacing one at a time. For DIAL w/ geom, replacing geometry barely changes the action (b) or the success rate (c), while replacing the visual goal is destructive. 
  }\vspace{-11pt}
  \label{fig:shortcut}
\end{figure}

\subsection{Analysis and Ablation Experiments} 

In this section, we train models for 20k iterations on RoboCasa-Geom-Train and evaluate their performance on the height variation category of RoboCasa-Geom. 

\noindent \textbf{Learning Shortcut.} Concatenating geometric features into DIAL's action conditioning, denoted as DIAL w/ geom in Fig.~\ref{fig:shortcut} (a), brings limited gain on height generalization. To examine how the model uses visual-goal, observation, and geometric features, we replace each feature in turn with its counterpart from another trajectory in open-loop and closed-loop experiments. As shown in Fig.~\ref{fig:shortcut} (b), replacing visual-goal features substantially changes the predicted actions, whereas replacing geometric features has little effect. The closed-loop results in Fig.~\ref{fig:shortcut} (c) show a similar pattern: replacing geometric features leaves the success rate largely unchanged. In contrast, GRAM makes use of all three feature groups and achieves better height generalization. These findings suggest that over-reliance on visual goals creates a learning shortcut that hinders the effective use of geometric information, thereby limiting height generalization.

\begin{figure}[t]
  \centering
  \includegraphics[width=0.96\linewidth]{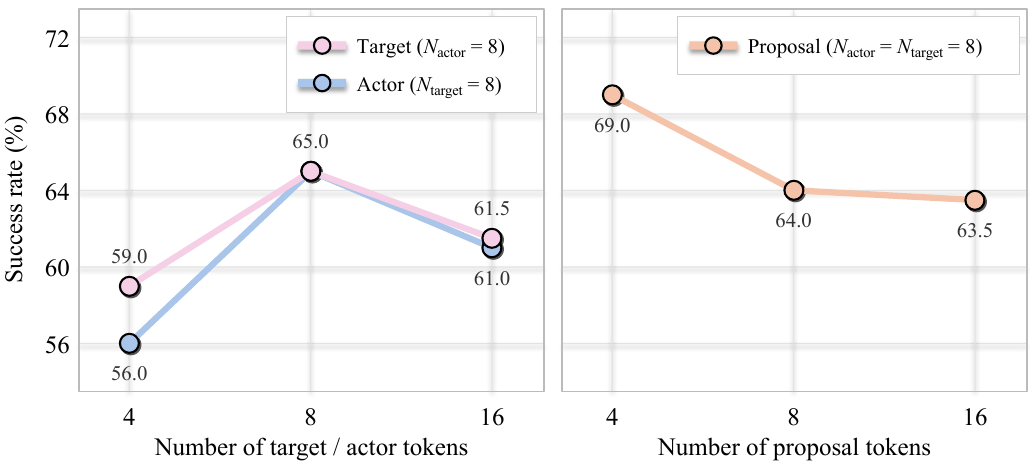}
  \vspace{-8pt}
  \caption{\textbf{Parameter analysis on number of tokens.} Each curve varies one type of token while keeping the others fixed as annotated. Proposal tokens are excluded for the target and actor curves. 
  }\vspace{-10pt}
  \label{fig:param}
\end{figure}

\noindent \textbf{Ablation Experiments.} We evaluate structural components and their supervision under a table height shift of $-10$ cm. As shown in Tab.~\ref{tab:ablations}, adding geometric features to DIAL only improves the success rate from 31.0\% to 35.5\%. The analysis in Fig.~\ref{fig:shortcut} suggests that the model over-relies on the visual-goal feature and largely ignores the added geometry. To alleviate this, we apply a dropout of 0.5 to the visual-goal feature during training, encouraging geometric feature use and raising success to 55.0\%, which still falls short of GRAM's 69.0\%. Structural ablations highlight the importance of target tokens, whose localization of task-relevant entities makes their geometry more accessible for action generation. Predictive world modeling also remains essential: removing visual-goal tokens reduces success from 65.0\% in (a) to 35.0\% in (e). With the full architecture retained, removing individual auxiliary losses causes relatively modest performance drops, whereas removing all of them in (j) substantially degrades performance. This highlights the importance of token supervision for effectively using geometry.  
We further study how the number of each token type affects performance in Fig.~\ref{fig:param}. For actor and target tokens, using 8 tokens gives the best result. Building on this setting, adding only 4 proposal tokens further improves the success rate from 65.0\% to 69.0\%, whereas using more proposal tokens does not lead to additional improvement.

\newcommand{\cmark}{\ding{51}}%
\newcommand{\xmark}{\ding{55}}%
\definecolor{sectionorange}{RGB}{253,234,212}%
\definecolor{absentgray}{RGB}{225,225,225}%
\begin{table}[t]
\centering
\small
\setlength{\tabcolsep}{4pt}%
\renewcommand{\arraystretch}{0.95}
\setlength{\aboverulesep}{0.2ex}\setlength{\belowrulesep}{0.3ex}%
\caption{\textbf{Ablation experiments.} Structural ablations evaluate the contributions of actor, target, relation, and proposal tokens. Loss ablations verify the effects of their respective objectives. }
\label{tab:ablations}\vspace{-2mm}
\begin{tabular}{c!{\vrule width\arrayrulewidth}*{5}{c}!{\vrule width\arrayrulewidth}c}
\toprule[0.7pt]
Method & \textbf{Goal} & \textbf{Actor} & \textbf{Target} & \textbf{Rel.} & \textbf{Prop.} & \textbf{SR(\%)} \\
\midrule[0.5pt]
DIAL & \cmark & \cellcolor{absentgray} & \cellcolor{absentgray} & \cellcolor{absentgray} & \cellcolor{absentgray} &31.0 \\
w/ geom & \cmark & \cellcolor{absentgray} & \cellcolor{absentgray} & \cellcolor{absentgray} & \cellcolor{absentgray} &35.5 \\
+dropout & \cmark & \cellcolor{absentgray} & \cellcolor{absentgray} & \cellcolor{absentgray} & \cellcolor{absentgray} &55.0 \\
\midrule[0.5pt]
\rowcolor{sectionorange}\multicolumn{7}{l}{\textit{Ablations on Structures}} \\
GRAM & \cmark & \cmark & \cmark & \cmark & \cmark & 69.0 \\
(a) & \cmark & \cmark & \cmark & \cmark & \xmark &65.0 \\
(b) & \cmark & \cmark & \cmark & \xmark & \xmark &62.0 \\
(c) & \cmark & \cmark & \xmark & \xmark & \xmark &35.5 \\
(d) & \cmark & \xmark & \cmark & \xmark & \xmark &59.5 \\
(e) & \xmark & \cmark & \cmark & \cmark & \xmark &35.0 \\
\midrule[0.5pt]
\rowcolor{sectionorange}\multicolumn{7}{l}{\textit{Ablations on Losses}} \\
(f) & \cmark & \cmark & \cmark & \cmark & \xmark & 63.5\\
(g) & \cmark & \cmark & \cmark & \xmark & \xmark & 62.0\\
(h) & \cmark & \cmark & \xmark & \xmark & \xmark &57.5 \\
(i) & \cmark & \xmark & \cmark & \xmark & \xmark &60.0 \\
(j) & \cmark & \xmark & \xmark & \xmark & \xmark &42.0 \\
\bottomrule[0.7pt]
\end{tabular}\vspace{-1pt}
\end{table}

\section{Conclusion} 

In this paper, we identify a learning shortcut in VLAs with predictive world modeling that limits the usage of geometric information. We propose GRAM to model geometric relations between task-relevant entities and decode them into action proposals, which enables policies to exploit both predictive world modeling and geometry. We also introduce the RoboCasa-Geom benchmark to systematically evaluate spatial generalization. Simulation and real-world humanoid robot experiments demonstrate GRAM's effectiveness. 

\section*{LLM Usage Statement} We used ChatGPT to assist with language editing and grammar correction in the manuscript. 
We used Claude Code to assist with implementing our method following an author-written outline. We also used Claude Code to help construct the benchmark and adapt the official repositories of baseline methods for training and evaluation on our benchmark. All AI-assisted text and code were reviewed and verified by the authors, who take full responsibility for the final content and experimental results.


{
    \small
    \bibliographystyle{ieeenat_fullname}
    \bibliography{main}

@String(CVPR= {IEEE Conf. Comput. Vis. Pattern Recog.})

@String(ECCV= {Eur. Conf. Comput. Vis.})

@String(ICLR = {Int. Conf. Learn. Represent.})

@String(CVPR  = {CVPR})

@String(ECCV  = {ECCV})

@String(ICLR  = {ICLR})

@article{brohan2023rt,
  title={Rt-2: Vision-language-action models transfer web knowledge to robotic control},
  author={Brohan, Anthony and Brown, Noah and Carbajal, Justice and Chebotar, Yevgen and Chen, Xi and Choromanski, Krzysztof and Ding, Tianli and Driess, Danny and Dubey, Avinava and Finn, Chelsea and others},
  journal={arXiv preprint arXiv:2307.15818},
  year={2023}
}

@article{kim2024openvla,
  title={Openvla: An open-source vision-language-action model},
  author={Kim, Moo Jin and Pertsch, Karl and Karamcheti, Siddharth and Xiao, Ted and Balakrishna, Ashwin and Nair, Suraj and Rafailov, Rafael and Foster, Ethan and Lam, Grace and Sanketi, Pannag and others},
  journal={arXiv preprint arXiv:2406.09246},
  year={2024}
}

@article{bjorck2025gr00t,
  title={Gr00t n1: An open foundation model for generalist humanoid robots},
  author={Bjorck, Johan and Casta{\~n}eda, Fernando and Cherniadev, Nikita and Da, Xingye and Ding, Runyu and Fan, Linxi and Fang, Yu and Fox, Dieter and Hu, Fengyuan and Huang, Spencer and others},
  journal={arXiv preprint arXiv:2503.14734},
  year={2025}
}

@article{intelligence2025pi_,
  title = {{$\pi_{0.5}$}: A {Vision-Language-Action} Model with Open-World Generalization},
  author={Intelligence, Physical and Black, Kevin and Brown, Noah and Darpinian, James and Dhabalia, Karan and Driess, Danny and Esmail, Adnan and Equi, Michael and Finn, Chelsea and Fusai, Niccolo and others},
  journal={arXiv preprint arXiv:2504.16054},
  year={2025}
}

@article{intelligence2025pi,
  title = {{$\pi^{*}_{0.6}$}: A {VLA} That Learns From Experience},
  author={Intelligence, Physical and Amin, Ali and Aniceto, Raichelle and Balakrishna, Ashwin and Black, Kevin and Conley, Ken and Connors, Grace and Darpinian, James and Dhabalia, Karan and DiCarlo, Jared and others},
  journal={arXiv preprint arXiv:2511.14759},
  year={2025}
}

@article{intelligence2026pi,
  title = {{$\pi_{0.7}$}: A Steerable Generalist Robotic Foundation Model with Emergent Capabilities},
  author={Intelligence, Physical and Ai, Bo and Amin, Ali and Aniceto, Raichelle and Balakrishna, Ashwin and Balke, Greg and Black, Kevin and Bokinsky, George and Cao, Shihao and Charbonnier, Thomas and others},
  journal={arXiv preprint arXiv:2604.15483},
  year={2026}
}

@article{black2024pi_0,
  title = {{$\pi_0$}: A {Vision-Language-Action} Flow Model for General Robot Control},
  author={Black, Kevin and Brown, Noah and Driess, Danny and Esmail, Adnan and Equi, Michael and Finn, Chelsea and Fusai, Niccolo and Groom, Lachy and Hausman, Karol and Ichter, Brian and others},
  journal={arXiv preprint arXiv:2410.24164},
  year={2024}
}

@article{cheang2024gr,
  title={Gr-2: A generative video-language-action model with web-scale knowledge for robot manipulation},
  author={Cheang, Chi-Lam and Chen, Guangzeng and Jing, Ya and Kong, Tao and Li, Hang and Li, Yifeng and Liu, Yuxiao and Wu, Hongtao and Xu, Jiafeng and Yang, Yichu and others},
  journal={arXiv preprint arXiv:2410.06158},
  year={2024}
}

@inproceedings{shen2026videovla,
  title={Videovla: Video generators can be generalizable robot manipulators},
  author={Shen, Yichao and Wei, Fangyun and Du, Zhiying and Liang, Yaobo and Lu, Yan and Yang, Jiaolong and Zheng, Nanning and Guo, Baining},
  booktitle={NeurIPS},
  year={2026}
}

@article{pai2025mimic,
  title={mimic-video: Video-action models for generalizable robot control beyond vlas},
  author={Pai, Jonas and Achenbach, Liam and Montesinos, Victoriano and Forrai, Benedek and Mees, Oier and Nava, Elvis},
  journal={arXiv preprint arXiv:2512.15692},
  year={2025}
}

@article{ye2026world,
  title={World action models are zero-shot policies},
  author={Ye, Seonghyeon and Ge, Yunhao and Zheng, Kaiyuan and Gao, Shenyuan and Yu, Sihyun and Kurian, George and Indupuru, Suneel and Tan, You Liang and Zhu, Chuning and Xiang, Jiannan and others},
  journal={arXiv preprint arXiv:2602.15922},
  year={2026}
}

@article{li2026causal,
  title={Causal world modeling for robot control},
  author={Li, Lin and Zhang, Qihang and Luo, Yiming and Yang, Shuai and Wang, Ruilin and Han, Fei and Yu, Mingrui and Gao, Zelin and Xue, Nan and Zhu, Xing and others},
  journal={arXiv preprint arXiv:2601.21998},
  year={2026}
}

@inproceedings{zhao2025cot,
  title={Cot-vla: Visual chain-of-thought reasoning for vision-language-action models},
  author={Zhao, Qingqing and Lu, Yao and Kim, Moo Jin and Fu, Zipeng and Zhang, Zhuoyang and Wu, Yecheng and Li, Zhaoshuo and Ma, Qianli and Han, Song and Finn, Chelsea and others},
  booktitle={CVPR},
  year={2025}
}

@article{zhong2026flowvla,
  title={Flowvla: Visual chain of thought-based motion reasoning for vision-language-action models},
  author={Zhong, Zhide and Yan, Haodong and Li, Junfeng and Liu, Xiangchen and Gong, Xin and Zhang, Tianran and Song, Wenxuan and Chen, Jiayi and Zheng, Xinhu and Wang, Hesheng and others},
  journal={IEEE Transactions on Robotics},
  year={2026},
  publisher={IEEE}
}

@article{chen2026dial,
  title={Dial: Decoupling intent and action via latent world modeling for end-to-end vla},
  author={Chen, Yi and Ge, Yuying and Zhou, Hui and Ding, Mingyu and Ge, Yixiao and Liu, Xihui},
  journal={arXiv preprint arXiv:2603.29844},
  year={2026}
}

@article{bai2025qwen3,
  title={Qwen3-vl technical report},
  author={Bai, Shuai and Cai, Yuxuan and Chen, Ruizhe and Chen, Keqin and Chen, Xionghui and Cheng, Zesen and Deng, Lianghao and Ding, Wei and Gao, Chang and Ge, Chunjiang and others},
  journal={arXiv preprint arXiv:2511.21631},
  year={2025}
}

@article{nasiriany2024robocasa,
  title={Robocasa: Large-scale simulation of everyday tasks for generalist robots},
  author={Nasiriany, Soroush and Maddukuri, Abhiram and Zhang, Lance and Parikh, Adeet and Lo, Aaron and Joshi, Abhishek and Mandlekar, Ajay and Zhu, Yuke},
  journal={arXiv preprint arXiv:2406.02523},
  year={2024}
}

@inproceedings{wen2025foundationstereo,
  title={Foundationstereo: Zero-shot stereo matching},
  author={Wen, Bowen and Trepte, Matthew and Aribido, Joseph and Kautz, Jan and Gallo, Orazio and Birchfield, Stan},
  booktitle={CVPR},
  year={2025}
}

@article{pointvla,
  title   = {PointVLA: Injecting the 3D World Into Vision-Language-Action Models},
  author  = {Li, Chengmeng and Wen, Junjie and Peng, Yaxin and Peng, Yan and Zhu, Yichen},
  journal = {IEEE Robotics and Automation Letters},
  volume  = {11},
  number  = {3},
  pages   = {2506--2513},
  year    = {2026},
  doi     = {10.1109/LRA.2026.3653303}
}

@inproceedings{geovla,
  title     = {GeoVLA: Empowering 3D Representations in Vision-Language-Action Models},
  author    = {Sun, Lin and Xie, Bin and Liu, Yingfei and Shi, Hao and Wang, Tiancai and Cao, Jiale},
  booktitle = {IROS},
  year      = {2026}
}

@inproceedings{any3dvla,
  title     = {Any3D-VLA: Enhancing VLA Robustness via Diverse Point Clouds},
  author    = {Fan, Xianzhe and Deng, Shengliang and Wu, Xiaoyang and Lu, Yuxiang and Li, Zhuoling and Yan, Mi and Zhang, Yujia and Zhang, Zhizheng and Wang, He and Zhao, Hengshuang},
  booktitle = {ICML},
  year      = {2026}
}

@article{3dthinkvla,
  title   = {3DThinkVLA: Endowing Vision-Language-Action Models with Latent 3D Priors via 3D-Thinking-Guided Co-training},
  author  = {Shi, Jiaxin and Zhang, Xidong and Zhu, Fucai and Li, Zhe and Zhu, Siyu and Yuan, Weihao},
  journal = {arXiv preprint arXiv:2606.04436},
  year    = {2026}
}

@inproceedings{geoalign,
  title     = {GeoAlign: Beyond Semantics with State-Guided Spatial Alignment in VLA Models},
  author    = {Chen, Yizhi and Cao, Zhanxiang and Peng, Xinyi and Zheng, Yixiao and Si, Xiaxi and Li, Yiheng and Yan, Liyun and Zhu, Keqi and Chen, Xueyun and Fu, Shengcheng and Zhan, Tianyue and Jia, Yufei and Yao, Jinming and Xie, Yan and Wang, Kun and Lu, Cewu and Gao, Yue},
  booktitle = {CoRL},
  year      = {2026}
}

@article{robotcentricpointmaps,
  title   = {See like a Robot: Robot-Centric Pointmaps for Vision-Language-Action Models},
  author  = {Lee, Byungkun and Hwang, Dongyoon and Kim, Dongjin and Lee, Hojoon and Park, Minho and Choo, Jaegul},
  journal = {arXiv preprint arXiv:2607.11498},
  year    = {2026}
}

@article{lift3dvla,
  title   = {Lift3D-VLA: Lifting VLA Models to 3D Geometry and Dynamics-Aware Manipulation},
  author  = {Liu, Jiaming and Wuwu, Qingpo and Han, Nuowei and Chen, Hao and Liu, Zhuoyang and Fei, Fan and Jia, Yueru and Gu, Chenyang and Guo, Yandong and Shi, Boxin and Zhang, Shanghang},
  journal = {arXiv preprint arXiv:2607.06564},
  year    = {2026}
}

@inproceedings{libero,
  title     = {LIBERO: Benchmarking Knowledge Transfer for Lifelong Robot Learning},
  author    = {Liu, Bo and Zhu, Yifeng and Gao, Chongkai and Feng, Yihao and Liu, Qiang and Zhu, Yuke and Stone, Peter},
  booktitle = {NeurIPS},
  year      = {2023}
}

@article{han2026geometric,
  title={Geometric Action Model for Robot Policy Learning},
  author={Han, Jisang and Jeon, Seonghu and Jung, Jaewoo and Zurbr{\"u}gg, Ren{\'e} and An, Honggyu and Portela, Tifanny and Hutter, Marco and Pollefeys, Marc and Kim, Seungryong and Hong, Sunghwan},
  journal={arXiv preprint arXiv:2606.17046},
  year={2026}
}

@article{qu2025spatialvla,
  title={Spatialvla: Exploring spatial representations for visual-language-action model},
  author={Qu, Delin and Song, Haoming and Chen, Qizhi and Yao, Yuanqi and Ye, Xinyi and Ding, Yan and Wang, Zhigang and Gu, JiaYuan and Zhao, Bin and Wang, Dong and others},
  journal={arXiv preprint arXiv:2501.15830},
  year={2025}
}

@inproceedings{manuelli2019kpam,
  title={KPAM: KeyPoint Affordances for Category-Level Robotic Manipulation},
  author={Manuelli, Lucas and Gao, Wei and Florence, Peter and Tedrake, Russ},
  booktitle={The International Symposium of Robotics Research},
  pages={132--157},
  year={2019},
  organization={Springer}
}

@inproceedings{kulkarni2019unsupervised,
  title={Unsupervised Learning of Object Keypoints for Perception and Control},
  author={Kulkarni, Tejas D and Gupta, Ankush and Ionescu, Catalin and Borgeaud, Sebastian and Reynolds, Malcolm and Zisserman, Andrew and Mnih, Volodymyr},
  booktitle={NeurIPS},
  year={2019}
}

@inproceedings{haldar2025point,
  title={Point Policy: Unifying Observations and Actions with Key Points for Robot Manipulation},
  author={Haldar, Siddhant and Pinto, Lerrel},
  booktitle={CoRL},
  year={2025}
}

@inproceedings{zeng2020transporter,
  title={Transporter Networks: Rearranging the Visual World for Robotic Manipulation},
  author={Zeng, Andy and Florence, Pete and Tompson, Jonathan and Welker, Stefan and Chien, Jonathan and Attarian, Maria and Armstrong, Travis and Krasin, Ivan and Duong, Dan and Sindhwani, Vikas and Lee, Johnny},
  booktitle={CoRL},
  year={2020}
}

@inproceedings{shridhar2022perceiver,
  title={Perceiver-Actor: A Multi-Task Transformer for Robotic Manipulation},
  author={Shridhar, Mohit and Manuelli, Lucas and Fox, Dieter},
  booktitle={CoRL},
  year={2022}
}

@inproceedings{zhang2024leveraging,
  title={Leveraging Locality to Boost Sample Efficiency in Robotic Manipulation},
  author={Zhang, Tong and Hu, Yingdong and You, Jiacheng and Gao, Yang},
  booktitle={CoRL},
  year={2024}
}

@article{yang2026beyond,
  title={Beyond World-Frame Action Heads: Motion-Centric Action Frames for Vision-Language-Action Models},
  author={Yang, Huoren and Zhao, Jianchao and Hu, Yusong and Ou, Qiguan and Gao, Yuyang and Ke, Wei and He, Yuhang and Dong, Songlin and Ma, Zhiheng and Gong, Yihong},
  journal={arXiv preprint arXiv:2605.11809},
  year={2026}
}

@inproceedings{lipman2022flow,
  title={Flow matching for generative modeling},
  author={Lipman, Yaron and Chen, Ricky TQ and Ben-Hamu, Heli and Nickel, Maximilian and Le, Matt},
  booktitle={ICLR},
  year={2023}
}

@article{dosovitskiy2020image,
  title={An image is worth 16x16 words: Transformers for image recognition at scale},
  author={Dosovitskiy, Alexey},
  journal={arXiv preprint arXiv:2010.11929},
  year={2020}
}

@inproceedings{vaswani2017attention,
  title={Attention is all you need},
  author={Vaswani, Ashish and Shazeer, Noam and Parmar, Niki and Uszkoreit, Jakob and Jones, Llion and Gomez, Aidan N and Kaiser, {\L}ukasz and Polosukhin, Illia},
  booktitle={NeurIPS},
  year={2017}
}

@inproceedings{wang2024dust3r,
  title={Dust3r: Geometric 3d vision made easy},
  author={Wang, Shuzhe and Leroy, Vincent and Cabon, Yohann and Chidlovskii, Boris and Revaud, Jerome},
  booktitle={CVPR},
  year={2024}
}

@article{pertsch2025fast,
  title={Fast: Efficient action tokenization for vision-language-action models},
  author={Pertsch, Karl and Stachowicz, Kyle and Ichter, Brian and Driess, Danny and Nair, Suraj and Vuong, Quan and Mees, Oier and Finn, Chelsea and Levine, Sergey},
  journal={arXiv preprint arXiv:2501.09747},
  year={2025}
}

@article{kim2025fine,
  title={Fine-tuning vision-language-action models: Optimizing speed and success},
  author={Kim, Moo Jin and Finn, Chelsea and Liang, Percy},
  journal={arXiv preprint arXiv:2502.19645},
  year={2025}
}

@article{yuan2026fast,
  title={Fast-wam: Do world action models need test-time future imagination?},
  author={Yuan, Tianyuan and Dong, Zibin and Liu, Yicheng and Zhao, Hang},
  journal={arXiv preprint arXiv:2603.16666},
  year={2026}
}

@article{guo2026unified,
  title={Unified 4d world action modeling from video priors with asynchronous denoising},
  author={Guo, Jun and Li, Qiwei and Li, Peiyan and Chen, Zilong and Sun, Nan and Su, Yifei and Wang, Heyun and Zhang, Yuan and Li, Xinghang and Liu, Huaping},
  journal={arXiv preprint arXiv:2604.26694},
  year={2026}
}

@article{bai2025qwen25vl,
  title={Qwen2.5-VL Technical Report},
  author={Bai, Shuai and Chen, Keqin and Liu, Xuejing and Wang, Jialin and Ge, Wenbin and Song, Sibo and Dang, Kai and Wang, Peng and Wang, Shijie and Tang, Jun and Zhong, Humen and Zhu, Yuanzhi and Yang, Mingkun and Li, Zhaohai and Wan, Jianqiang and Wang, Pengfei and Ding, Wei and Fu, Zheren and Xu, Yiheng and Ye, Jiabo and Zhang, Xi and Xie, Tianbao and Cheng, Zesen and Zhang, Hang and Yang, Zhibo and Xu, Haiyang and Lin, Junyang},
  journal={arXiv preprint arXiv:2502.13923},
  year={2025}
}

@inproceedings{ye2026starvla,
  title={{StarVLA-$\alpha$}: Reducing Complexity in Vision-Language-Action Systems},
  author={Ye, Jinhui and Gao, Ning and Yang, Senqiao and Zheng, Jinliang and Wang, Zixuan and Chen, Yuxin and Chen, Pengguang and Chen, Yilun and Liu, Shu and Jia, Jiaya},
  booktitle={ECCV},
  year={2026}
}

@inproceedings{wang2025vggt,
  title={Vggt: Visual geometry grounded transformer},
  author={Wang, Jianyuan and Chen, Minghao and Karaev, Nikita and Vedaldi, Andrea and Rupprecht, Christian and Novotny, David},
  booktitle={CVPR},
  year={2025}
}

@inproceedings{wang2026vggt,
  title={{VGGT-$\Omega$}},
  author={Wang, Jianyuan and Chen, Minghao and Zhang, Shangzhan and Karaev, Nikita and Sch{\"o}nberger, Johannes and Labatut, Patrick and Bojanowski, Piotr and Novotny, David and Vedaldi, Andrea and Rupprecht, Christian},
  booktitle={CVPR},
  year={2026}
}

@inproceedings{cao2026vggt,
  title={Vggt-det: Mining vggt internal priors for sensor-geometry-free multi-view indoor 3d object detection},
  author={Cao, Yang and Wu, Feize and Chen, Dave Zhenyu and Zhong, Yingji and Hong, Lanqing and Xu, Dan},
  booktitle={CVPR},
  year={2026}
}

@article{kerbl20233d,
  title={3d gaussian splatting for real-time radiance field rendering.},
  author={Kerbl, Bernhard and Kopanas, Georgios and Leimk{\"u}hler, Thomas and Drettakis, George and others},
  journal={ACM Trans. Graph.},
  volume={42},
  number={4},
  pages={139--1},
  year={2023}
}

@inproceedings{zhong2025taming,
  title={Taming video diffusion prior with scene-grounding guidance for 3d gaussian splatting from sparse inputs},
  author={Zhong, Yingji and Li, Zhihao and Chen, Dave Zhenyu and Hong, Lanqing and Xu, Dan},
  booktitle={CVPR},
  year={2025}
}

@inproceedings{zhong2024cvt,
  title={Cvt-xrf: Contrastive in-voxel transformer for 3d consistent radiance fields from sparse inputs},
  author={Zhong, Yingji and Hong, Lanqing and Li, Zhenguo and Xu, Dan},
  booktitle={CVPR},
  year={2024}
}

@article{wan2025wan,
  title={Wan: Open and advanced large-scale video generative models},
  author={Wan, Team and Wang, Ang and Ai, Baole and Wen, Bin and Mao, Chaojie and Xie, Chen-Wei and Chen, Di and Yu, Feiwu and Zhao, Haiming and Yang, Jianxiao and others},
  journal={arXiv preprint arXiv:2503.20314},
  year={2025}
}
}

\clearpage
\setcounter{page}{1}
\maketitlesupplementary

\renewcommand{\thefigure}{A\arabic{figure}}
\renewcommand{\thetable}{A\arabic{table}}
\renewcommand{\thesection}{\Alph{section}}
\renewcommand{\theHfigure}{supp.\arabic{figure}}
\renewcommand{\theHtable}{supp.\arabic{table}}
\renewcommand{\theHsection}{supp.\Alph{section}}
\setcounter{figure}{0}
\setcounter{table}{0}
\setcounter{section}{0}

\section{Training Data and Test Settings}
\subsection{Simulation Experiments}
All methods are trained on 24 RoboCasa GR1 Tabletop tasks~\cite{nasiriany2024robocasa} with the same single egocentric camera view and the same language instructions. The official RoboCasa GR1 Tabletop training set contains 1,000 trajectories for each of its 24 tasks. For each method, the model evaluated on the official benchmark and its out-of-distribution variants is trained on the official data, and the model evaluated on RoboCasa-Geom is trained on the mixture of the official data and RoboCasa-Geom-Train. The two runs of a method differ only in the training data. More details of RoboCasa-Geom and RoboCasa-Geom-Train are in Sec.~\ref{sec:suppl_geombench}. 

\subsection{Real-World Experiments}
The real-world models are trained on about 60k teleoperated trajectories collected on the IRON humanoid robot. Below, we describe the table heights covered by the training data, and how the test settings of each task relate to them.

\noindent\textbf{Table heights in the training data.} Almost all of the 60k trajectories are collected at a table height of either 90\,cm or 100\,cm. In addition, 160 trajectories are collected at four other table heights, 40 at each of 87.5, 97.5, 107.5 and 112.5\,cm. We collect these multi-height trajectories to encourage the policy to exploit geometric information.

\noindent\textbf{Task 1: absolute height variation.} The test table heights are 88, 90, 92, 94 and 96\,cm. Only 90\,cm appears in the training data. The other four heights are unseen. Task 1 therefore evaluates interpolation to unseen table heights, not extrapolation. We do not test table heights above 96\,cm, because we observe that on higher tables the policy already succeeds with high probability by adopting a posture with both arms raised.

\noindent\textbf{Task 2: relational height variation.} All test cases use a table height of 94\,cm, which does not appear in the training data. On this table, we raise either the object, by 1 or 2 books, or the placement container, by 1, 2 or 3 books. Such cases are almost absent from the training data. Only 15 of the 160 multi-height trajectories have a book under the object, and none of them has a book under the container. Task 2 is therefore harder than Task 1. Besides the unseen table height, the policy must also handle an object or a container that is raised above the table.

\noindent\textbf{Task 3: structural height variation.} All test cases also use a table height of 94\,cm, which does not appear in the training data. The training data contains many trajectories that place objects into a shelf. However, most of them do not specify a tier in the instruction, and the object is placed on an arbitrary tier. Only about 4\% of these shelf trajectories have an instruction that names the tier. The policy therefore has to learn, from this small amount of data, how a tier named in the instruction corresponds to a placement height in the shelf.

\section{Implementation Details}
\label{sec:supp_impl}

\subsection{Simulation Experiments}

\noindent\textbf{StarVLA variants.} GR00T~\cite{bjorck2025gr00t}-, $\pi$~\cite{black2024pi_0}-, FAST~\cite{pertsch2025fast}-, OFT~\cite{kim2025fine}- and SpatialVLA~\cite{qu2025spatialvla}-Qwen3 are trained with the StarVLA~\cite{ye2026starvla} codebase from Qwen3-VL-4B~\cite{bai2025qwen3}, with all parameters trainable. GR00T-, $\pi$-, FAST- and OFT-Qwen3 share the VLM and differ in the action head: GR00T-Qwen3 uses a flow-matching DiT, $\pi$-Qwen3 a layer-wise flow-matching expert, FAST-Qwen3 autoregressive FAST tokens and OFT-Qwen3 parallel regression. SpatialVLA-Qwen3 re-implements the geometry module of SpatialVLA~\cite{qu2025spatialvla} on top of GR00T-Qwen3, so that it is compared with GRAM under the same backbone and the same geometric input: an Ego3D sinusoidal position encoding with 8 frequencies of the FoundationStereo~\cite{wen2025foundationstereo} pointmap, pooled to the $8\times8$ visual-token grid, is added to the visual tokens before the LLM. The pointmap is computed offline for the training data and online from the simulated stereo pair at test time, so no ground-truth depth is used. GR00T-, $\pi$- and SpatialVLA-Qwen3 take the joint state as input, whereas FAST- and OFT-Qwen3 do not. We use AdamW with peak learning rates of $10^{-5}$ for the VLM and $10^{-4}$ for the action head and the position encoding, a cosine schedule and 5k warm-up iterations, and train for 100k iterations, or 80k iterations for SpatialVLA-Qwen3. At test time, the flow-matching variants use 4 denoising steps.

\noindent \textbf{$\pi_{0.5}$}~\cite{intelligence2025pi_} is fine-tuned with the official openpi codebase from the released $\pi_{0.5}$ base checkpoint, which consists of PaliGemma 2B and a 300M action expert. All parameters are trained, with an EMA decay of 0.999. Following the official $\pi_{0.5}$ recipe, the model uses no proprioceptive input. We use AdamW with a peak learning rate of $5\times10^{-5}$ and 10k warm-up iterations, and train for 30k iterations. At test time, it uses 10 flow-matching steps.

\noindent\textbf{GR00T N1.6}~\cite{bjorck2025gr00t} is fine-tuned with the official codebase from the released GR00T-N1.6-3B checkpoint. The vision encoder and the LLM are frozen except for the top 4 LLM layers, which are tuned together with the projector and the flow-matching action DiT. Following the official recipe, arm and hand actions are predicted relative to the current state and waist actions in absolute form. We use AdamW with a peak learning rate of $10^{-4}$, a cosine schedule and 5\% warm-up, and train for 30k iterations. At test time, it uses 4 denoising steps.

\noindent\textbf{FastWAM}~\cite{yuan2026fast} is trained with the official codebase from Wan2.2-TI2V-5B~\cite{wan2025wan}. Its video DiT is trained jointly with a 1B action DiT, with a video flow-matching loss and an action loss of equal weight. The VAE and the text encoder are frozen and the text embeddings are cached. We use AdamW with a peak learning rate of $10^{-4}$, a cosine schedule and 5\% warm-up, and train for 80k iterations. At test time, FastWAM denoises only the actions with 10 steps, without generating future video.

\noindent\textbf{X-WAM}~\cite{guo2026unified} is trained with the official codebase from Wan2.2-TI2V-5B, without the released X-WAM checkpoint. Its depth branch, 10 blocks copied from the Wan blocks, regresses the VAE latents of the simulator's ground-truth depth during training, and the proprioceptive state is denoised and supervised alongside the actions. The VAE and the text encoder are frozen and the text embeddings are cached. We use AdamW with a peak learning rate of $10^{-4}$, a cosine schedule and 1k warm-up iterations, and train for 80k iterations. At test time, X-WAM samples only the actions with 10 steps and generates neither video nor depth, so no depth is used at test time.

\noindent\textbf{DIAL}~\cite{chen2026dial} is trained with the official codebase and recipe. We use AdamW with a peak learning rate of $10^{-4}$, a cosine schedule and 5\% warm-up, and train for 80k iterations, the same as GRAM. At test time, it uses 4 denoising steps. Note that we do not apply the two-stage training of DIAL in simulation, as we empirically find that it brings limited improvement there, whereas we adopt it in the real-world experiments.

\noindent\textbf{GRAM} is implemented on the DIAL codebase and shares its backbone Qwen2.5-VL-3B~\cite{bai2025qwen25vl}, its visual-goal prediction and its action expert, so that the two differ only in the geometric components. The geometric input is a camera-frame pointmap back-projected from the depth that FoundationStereo~\cite{wen2025foundationstereo} with 32 refinement iterations estimates from a stereo pair, for which the simulator renders a second egocentric view shifted by 6\,cm. The pointmap is encoded by a trainable copy of the vision encoder of the VLM. $N_{\mathrm{actor}}$, $N_{\mathrm{target}}$ and $N_{\mathrm{prop}}$ are 8, 8 and 4, the 4 proposal tokens are supervised on the hand positions at chunk steps 3, 7, 11 and 15 of the 16-step chunk, and $\lambda_{\mathrm{aux}}=0.1$. The vision encoder of the VLM itself is frozen, and the LLM, the projectors, the action expert and the geometric components are trained. We use AdamW with a peak learning rate of $10^{-4}$, a cosine schedule and 5\% warm-up, and train for 80k iterations. At test time, it uses 4 denoising steps and executes all 16 predicted actions.

\subsection{Real-World Experiments}
\noindent \textbf{Common setup.} For a controlled comparison, each method's model is ported from its official codebase into a common training and deployment framework, so that all methods share the data pipeline, the observation, the action space and the inference wrapper. 
The policy observes the undistorted right image of the IRON head stereo camera at $588\times336$, the proprioceptive state and the language instruction. In both the state and the action, the arms are represented by their wrist poses rather than their joint angles, and the head, waist and hands by their joint angles. The 54-dimensional state contains the pose of each wrist, given by a 3D position and a 6D rotation, the three head joint angles and the three waist joint angles, each triple encoded as a 6D rotation, and the sine and cosine of the 6 joint positions of each dexterous hand. The wrist poses are computed by forward kinematics from the measured joint angles and are expressed in the torso frame, \textit{i.e.}, the frame of the link after the three waist joints. The policy predicts a chunk of $H=50$ actions, and each action has 42 dimensions. For each wrist, the action gives the target pose relative to the wrist pose at the current observation, expressed in the local frame of that pose. The remaining dimensions are the absolute head and waist joint angles, each triple encoded as a 6D rotation, and the absolute 6-dimensional command of each dexterous hand. At deployment, the relative wrist targets are converted back to wrist poses in the torso frame and sent, together with the head, waist and hand commands, to the robot's controller.

\noindent \textbf{$\pi_{0.5}$}~\cite{intelligence2025pi_} is fine-tuned from the released $\pi_{0.5}$ base checkpoint with all parameters trained and an EMA decay of 0.999. The proprioceptive state is provided as discretized tokens in the language prompt, following the discrete state input of $\pi_{0.5}$. We use AdamW with a peak learning rate of $5\times10^{-5}$ and 10k warm-up iterations, and train for 40k iterations.

\noindent\textbf{GR00T N1.6}~\cite{bjorck2025gr00t} is fine-tuned from the released GR00T-N1.6-3B checkpoint. The vision encoder and the LLM are frozen, and the projector, the vision-language layer normalization and the flow-matching action DiT are tuned. We use AdamW with a peak learning rate of $5\times10^{-5}$, a cosine schedule and 4k warm-up iterations, and train for 40k iterations.

\noindent\textbf{DIAL}~\cite{chen2026dial} follows the two-stage training. The visual goal is the observation at the end of the action chunk. In the first stage, the action expert is conditioned on the vision-encoder features of the ground-truth goal frame. In the second stage, initialized from the first, the model is trained end to end with the predicted visual goal. For each stage, we use AdamW with a peak learning rate of $10^{-4}$, a cosine schedule and 2k warm-up iterations, and train for 40k iterations.

\noindent\textbf{GRAM} uses the same two-stage training, optimizer and schedule as DIAL. It differs from the simulation model in two aspects. The stereo pair comes from the rectified left and right images of the head camera, where the left image is used only for depth estimation. The pointmap is encoded by 4 transformer layers trained from scratch with 61M parameters, instead of a trainable copy of the VLM vision encoder. The 4 proposal tokens are supervised at the same relative positions of the 50-step chunk, namely chunk steps 12, 24, 37 and 49.

\section{Details on RoboCasa-Geom}\label{sec:suppl_geombench}

\begin{table}[t]
\centering
\small
\setlength{\tabcolsep}{4pt}
\caption{\textbf{Offset ranges (cm) of RoboCasa-Geom-Train.} $X$: lateral variation;
$Y$: depth variation; $Z$: table height variation.}\vspace{-2mm}
\label{tab:supp_train_ranges}
\begin{tabular}{lccc}
\toprule[0.7pt]
Task & $X$ & $Y$ & $Z$ \\
\midrule
18 Pick-and-Place tasks & $[-5,+5]$ & $[-5,+5]$ & $[-8,+4]$ \\
PnPBottleToCabinetClose & $[-5,+5]$ & $[0,+5]$ & $[-8,+4]$ \\
PnPPotatoToMicrowaveClose & $[-5,+5]$ & $[-5,+5]$ & $[-6,+4]$ \\
PnPMilkToMicrowaveClose & $[-5,+5]$ & $[-5,0]$ & $[-4,+4]$ \\
PnPCanToDrawerClose & $[-5,+5]$ & $[-5,0]$ & $[-4,+4]$ \\
PnPCupToDrawerClose & $[-5,+5]$ & $[-5,0]$ & $[-2,+4]$ \\
PnPWineToCabinetClose & -- & -- & -- \\
\bottomrule[0.7pt]
\end{tabular}\vspace{-3mm}
\end{table}

\subsection{RoboCasa-Geom-Train}
RoboCasa-Geom-Train is generated from the official trajectories by rigidly moving the workspace relative to the robot and replaying the demonstration. For each source trajectory, we either translate the whole tabletop (the table and every object on it) laterally ($X$) or in depth ($Y$), or change the table height ($Z$), keeping the robot base fixed. The recorded end-effector targets are shifted by the same offset, and the joint trajectory is re-solved with the simulator's inverse kinematics. The re-solved trajectory is then replayed in the shifted scene without any feedback correction. A trajectory is kept only if the task succeeds in this replay, and the kept trajectories are re-rendered with the training cameras. 
Each task receives 1,000 trajectories, and every trajectory is shifted along a single axis, so the three axes never vary together during training: 200 nominal trajectories, 200 shifted in $X$, 300 in $Y$ and 300 in $Z$, with offsets drawn uniformly from the task's range in Tab.~\ref{tab:supp_train_ranges}. Ranges are narrower for some articulated tasks, where larger shifts make the demonstration fail (\eg, the drawer becomes unreachable). Note that PnPWineToCabinetClose is not augmented.

\subsection{Interpolation and Extrapolation} \label{sec:supp_interp} 
\noindent The single-axis tests shift the workspace along one axis, using the same rigid translation as RoboCasa-Geom-Train, in which the whole tabletop moves relative to the robot while the robot base stays fixed. They cover all 24 tasks, and the tested offsets are listed in Tab.~\ref{tab:supp_labels}. An offset is labeled \emph{interpolation} if it lies inside the training range of the task given in Tab.~\ref{tab:supp_train_ranges}, and \emph{extrapolation} otherwise. Since the training ranges differ across tasks, the same offset can be interpolation for one task and extrapolation for another, and Tab.~\ref{tab:supp_labels} marks the label of every offset for each task. 

\subsection{Combinatorial Generalization} \label{sec:supp_combo} 
\noindent The combinatorial generalization tests shift the workspace along two axes at the same time, using the same rigid translation as the single-axis tests. They cover all 24 tasks. The offsets are $Z\times Y=\{\pm4,\pm8\}\times\{+5,+10\}$, $Z\times X=\{\pm4,\pm8\}\times\{\pm5,\pm10\}$ and $Y\times X=\{+5,+10\}\times\{\pm5,\pm10\}$, which give 8, 16 and 8 configurations per task, respectively. Training never shifts two axes together, so every combination is unseen, even when both offsets lie inside their training ranges. These tests therefore measure whether a model can compose geometric variations that it has only observed separately.

\subsection{Relational Generalization} \label{sec:supp_relative} 
\noindent The relational tests keep the table fixed and change the relative position of the object and the placement target, which is never varied in training. They are defined for the 18 Pick-and-Place tasks. The object and the target are shifted independently, each by 0, $+5$ or $+10$\,cm in depth, or by 0, $-5$ or $-10$\,cm laterally. Excluding the case in which neither is shifted, this gives 8 depth and 8 lateral configurations per task. When the object and the target receive the same offset, the configuration is close to a global shift and serves as a reference. 

\subsection{Feasibility Check} \label{sec:supp_feasibility} 
\noindent A test case refers to one task under one configuration. Before any model is evaluated, every candidate test case goes through a feasibility check, and only the test cases that pass it are scored. The check applies to all three types of tests, but its content depends on the type. Every test case must pass a scene validity check, in which the scene is reset 20 times, or 40 times for the relational tests, to verify that it is stable and that the placement is valid. The single-axis and combinatorial test cases must also pass a reachability check. We apply the offset of the configuration to about 30 training demonstrations of the task with the same procedure as RoboCasa-Geom-Train and replay them without any feedback correction. Whenever the Wilson interval of the replay success rate straddles the threshold of 0.3, we add demonstrations, up to 100 in total. The test case is kept if the replay success rate is at least 0.3. This check takes about 60k replays in total. The relational test cases change the placement of the object and the target rather than shifting the whole workspace, so they have no corresponding demonstrations to replay and are only checked for scene validity. 

Of the 1,656 candidate test cases, 1,549 are kept, namely 542 of the 600 single-axis test cases, 719 of the 768 combinatorial test cases and all 288 relational test cases. Most removals come from large lateral shifts to the left, which require the right hand to cross the body midline, and from the articulated tasks. The number of tasks that pass the check at each offset is listed in the last row of Tab.~\ref{tab:supp_labels} and in the \#tasks rows of Tabs.~\ref{tab:supp_axis_single} to~\ref{tab:supp_axis_rel}. 

\section{More Results}

\subsection{Inference Overhead}
\label{sec:supp_latency}

Tab.~\ref{tab:supp_latency} reports the inference cost of all methods on the same hardware. GRAM costs 316\,ms per policy call, including FoundationStereo depth estimation on the stereo pair. Because GRAM executes all 16 predicted actions, its amortized cost is 19.8\,ms per environment step, below that of the world action models FastWAM and X-WAM, which execute 10 of 32 predicted actions. Compared with DIAL, GRAM adds about 177\,ms per policy call, which comes mostly from FoundationStereo and the geometric branch and amounts to 11\,ms per environment step.

\subsection{Expanded Results}

\noindent Tabs.~\ref{tab:supp_axis_single} to~\ref{tab:supp_axis_rel} complement Tab.~\ref{tab:simulation} of the main paper by reporting the success rates of all methods at every offset of each RoboCasa-Geom category. GRAM shows a clear advantage on most configurations. It achieves the highest average in every category, with the largest margins when the table height changes.

\section{Limitations}
\noindent Although GRAM achieves the best results on RoboCasa-Geom, its average success rates on the single-axis, combinatorial and relational tests remain between 60\% and 80\%, even though it relies on strong geometric estimation from stereo depth. At the largest offsets, the success rate drops further and falls below 50\%. The current method is therefore still far from solving spatial generalization, and closing this gap, in particular for large extrapolation beyond the training range, is left as future work.

\providecolor{sectionorange}{RGB}{253,234,212}%
\begin{table*}[t]
\centering
\small
\setlength{\aboverulesep}{0.2ex}\setlength{\belowrulesep}{0.3ex}%
\setlength{\tabcolsep}{2.2pt}
\caption{\textbf{Interpolation and extrapolation labels of the single-axis test offsets.} The upper block lists the
18 Pick-and-Place tasks and the lower block the 6 articulated tasks, with the training ranges of
Tab.~\ref{tab:supp_train_ranges}. $\bullet$ marks an interpolation offset, which lies inside the training range of the
task with the endpoints included, and $\circ$ marks an extrapolation offset. -- marks an offset that fails the
feasibility check of Sec.~\ref{sec:supp_feasibility} and is therefore not scored. The $Z$ offset of 0 is the nominal
scene. The last row gives the number of scored tasks out of 24 at each offset. PnPWineToCabinetClose is not augmented, so all of its nonzero offsets are extrapolation. All
offsets are in cm.}\vspace{-2mm}
\label{tab:supp_labels}
\resizebox{\textwidth}{!}{%
\begin{tabular}{lccccccc|cccccccc|ccccccccccc}
\toprule[0.7pt]
& \multicolumn{7}{c|}{$X$} & \multicolumn{8}{c|}{$Y$} & \multicolumn{11}{c}{$Z$} \\
\cmidrule(lr){2-8} \cmidrule(lr){9-16} \cmidrule(lr){17-27}
Task & $-25$ & $-20$ & $-15$ & $-10$ & $-5$ & $+5$ & $+10$ & $-5$ & $-2.5$ & $+2.5$ & $+5$ & $+7.5$ & $+10$ & $+12.5$ & $+15$ & $-12$ & $-10$ & $-8$ & $-6$ & $-4$ & $-2$ & $0$ & $+2$ & $+4$ & $+6$ & $+8$ \\
\midrule[0.5pt]
\rowcolor{sectionorange}\multicolumn{27}{l}{\textit{Pick-and-Place}} \\
CuttingboardToBasket & -- & -- & $\circ$ & $\circ$ & $\bullet$ & $\bullet$ & $\circ$ & $\bullet$ & $\bullet$ & $\bullet$ & $\bullet$ & $\circ$ & $\circ$ & $\circ$ & $\circ$ & $\circ$ & $\circ$ & $\bullet$ & $\bullet$ & $\bullet$ & $\bullet$ & $\bullet$ & $\bullet$ & $\bullet$ & $\circ$ & $\circ$ \\
CuttingboardToCardboardbox & -- & $\circ$ & $\circ$ & $\circ$ & $\bullet$ & $\bullet$ & $\circ$ & $\bullet$ & $\bullet$ & $\bullet$ & $\bullet$ & $\circ$ & $\circ$ & $\circ$ & $\circ$ & $\circ$ & $\circ$ & $\bullet$ & $\bullet$ & $\bullet$ & $\bullet$ & $\bullet$ & $\bullet$ & $\bullet$ & $\circ$ & $\circ$ \\
CuttingboardToPan & -- & $\circ$ & $\circ$ & $\circ$ & $\bullet$ & $\bullet$ & $\circ$ & $\bullet$ & $\bullet$ & $\bullet$ & $\bullet$ & $\circ$ & $\circ$ & $\circ$ & $\circ$ & $\circ$ & $\circ$ & $\bullet$ & $\bullet$ & $\bullet$ & $\bullet$ & $\bullet$ & $\bullet$ & $\bullet$ & $\circ$ & $\circ$ \\
CuttingboardToPot & -- & $\circ$ & $\circ$ & $\circ$ & $\bullet$ & $\bullet$ & $\circ$ & $\bullet$ & $\bullet$ & $\bullet$ & $\bullet$ & $\circ$ & $\circ$ & $\circ$ & $\circ$ & $\circ$ & $\circ$ & $\bullet$ & $\bullet$ & $\bullet$ & $\bullet$ & $\bullet$ & $\bullet$ & $\bullet$ & $\circ$ & $\circ$ \\
CuttingboardToTieredbasket & -- & -- & $\circ$ & $\circ$ & $\bullet$ & $\bullet$ & $\circ$ & $\bullet$ & $\bullet$ & $\bullet$ & $\bullet$ & $\circ$ & $\circ$ & $\circ$ & $\circ$ & $\circ$ & $\circ$ & $\bullet$ & $\bullet$ & $\bullet$ & $\bullet$ & $\bullet$ & $\bullet$ & $\bullet$ & $\circ$ & $\circ$ \\
PlacematToBasket & -- & -- & -- & $\circ$ & $\bullet$ & $\bullet$ & $\circ$ & $\bullet$ & $\bullet$ & $\bullet$ & $\bullet$ & $\circ$ & $\circ$ & $\circ$ & $\circ$ & $\circ$ & $\circ$ & $\bullet$ & $\bullet$ & $\bullet$ & $\bullet$ & $\bullet$ & $\bullet$ & $\bullet$ & $\circ$ & $\circ$ \\
PlacematToBowl & -- & $\circ$ & $\circ$ & $\circ$ & $\bullet$ & $\bullet$ & $\circ$ & $\bullet$ & $\bullet$ & $\bullet$ & $\bullet$ & $\circ$ & $\circ$ & $\circ$ & $\circ$ & $\circ$ & $\circ$ & $\bullet$ & $\bullet$ & $\bullet$ & $\bullet$ & $\bullet$ & $\bullet$ & $\bullet$ & $\circ$ & $\circ$ \\
PlacematToPlate & -- & $\circ$ & $\circ$ & $\circ$ & $\bullet$ & $\bullet$ & $\circ$ & $\bullet$ & $\bullet$ & $\bullet$ & $\bullet$ & $\circ$ & $\circ$ & $\circ$ & $\circ$ & $\circ$ & $\circ$ & $\bullet$ & $\bullet$ & $\bullet$ & $\bullet$ & $\bullet$ & $\bullet$ & $\bullet$ & $\circ$ & $\circ$ \\
PlacematToTieredshelf & -- & $\circ$ & $\circ$ & $\circ$ & $\bullet$ & $\bullet$ & $\circ$ & $\bullet$ & $\bullet$ & $\bullet$ & $\bullet$ & $\circ$ & $\circ$ & $\circ$ & $\circ$ & $\circ$ & $\circ$ & $\bullet$ & $\bullet$ & $\bullet$ & $\bullet$ & $\bullet$ & $\bullet$ & $\bullet$ & $\circ$ & $\circ$ \\
PlateToBowl & $\circ$ & $\circ$ & $\circ$ & $\circ$ & $\bullet$ & $\bullet$ & $\circ$ & $\bullet$ & $\bullet$ & $\bullet$ & $\bullet$ & $\circ$ & $\circ$ & $\circ$ & $\circ$ & $\circ$ & $\circ$ & $\bullet$ & $\bullet$ & $\bullet$ & $\bullet$ & $\bullet$ & $\bullet$ & $\bullet$ & $\circ$ & $\circ$ \\
PlateToCardboardbox & -- & -- & $\circ$ & $\circ$ & $\bullet$ & $\bullet$ & $\circ$ & $\bullet$ & $\bullet$ & $\bullet$ & $\bullet$ & $\circ$ & $\circ$ & $\circ$ & $\circ$ & $\circ$ & $\circ$ & $\bullet$ & $\bullet$ & $\bullet$ & $\bullet$ & $\bullet$ & $\bullet$ & $\bullet$ & $\circ$ & $\circ$ \\
PlateToPan & $\circ$ & $\circ$ & $\circ$ & $\circ$ & $\bullet$ & $\bullet$ & $\circ$ & $\bullet$ & $\bullet$ & $\bullet$ & $\bullet$ & $\circ$ & $\circ$ & $\circ$ & $\circ$ & $\circ$ & $\circ$ & $\bullet$ & $\bullet$ & $\bullet$ & $\bullet$ & $\bullet$ & $\bullet$ & $\bullet$ & $\circ$ & $\circ$ \\
PlateToPlate & $\circ$ & $\circ$ & $\circ$ & $\circ$ & $\bullet$ & $\bullet$ & $\circ$ & $\bullet$ & $\bullet$ & $\bullet$ & $\bullet$ & $\circ$ & $\circ$ & $\circ$ & $\circ$ & $\circ$ & $\circ$ & $\bullet$ & $\bullet$ & $\bullet$ & $\bullet$ & $\bullet$ & $\bullet$ & $\bullet$ & $\circ$ & $\circ$ \\
TrayToCardboardbox & -- & -- & $\circ$ & $\circ$ & $\bullet$ & $\bullet$ & $\circ$ & $\bullet$ & $\bullet$ & $\bullet$ & $\bullet$ & $\circ$ & $\circ$ & $\circ$ & $\circ$ & $\circ$ & $\circ$ & $\bullet$ & $\bullet$ & $\bullet$ & $\bullet$ & $\bullet$ & $\bullet$ & $\bullet$ & $\circ$ & $\circ$ \\
TrayToPlate & -- & $\circ$ & $\circ$ & $\circ$ & $\bullet$ & $\bullet$ & $\circ$ & $\bullet$ & $\bullet$ & $\bullet$ & $\bullet$ & $\circ$ & $\circ$ & $\circ$ & $\circ$ & $\circ$ & $\circ$ & $\bullet$ & $\bullet$ & $\bullet$ & $\bullet$ & $\bullet$ & $\bullet$ & $\bullet$ & $\circ$ & $\circ$ \\
TrayToPot & -- & -- & $\circ$ & $\circ$ & $\bullet$ & $\bullet$ & $\circ$ & $\bullet$ & $\bullet$ & $\bullet$ & $\bullet$ & $\circ$ & $\circ$ & $\circ$ & $\circ$ & $\circ$ & $\circ$ & $\bullet$ & $\bullet$ & $\bullet$ & $\bullet$ & $\bullet$ & $\bullet$ & $\bullet$ & $\circ$ & $\circ$ \\
TrayToTieredbasket & -- & -- & $\circ$ & $\circ$ & $\bullet$ & $\bullet$ & $\circ$ & $\bullet$ & $\bullet$ & $\bullet$ & $\bullet$ & $\circ$ & $\circ$ & $\circ$ & $\circ$ & $\circ$ & $\circ$ & $\bullet$ & $\bullet$ & $\bullet$ & $\bullet$ & $\bullet$ & $\bullet$ & $\bullet$ & $\circ$ & $\circ$ \\
TrayToTieredshelf & -- & $\circ$ & $\circ$ & $\circ$ & $\bullet$ & $\bullet$ & $\circ$ & $\bullet$ & $\bullet$ & $\bullet$ & $\bullet$ & $\circ$ & $\circ$ & $\circ$ & $\circ$ & $\circ$ & $\circ$ & $\bullet$ & $\bullet$ & $\bullet$ & $\bullet$ & $\bullet$ & $\bullet$ & $\bullet$ & $\circ$ & $\circ$ \\
\midrule[0.5pt]
\rowcolor{sectionorange}\multicolumn{27}{l}{\textit{Articulated Tasks}} \\
PnPBottleToCabinetClose & -- & -- & $\circ$ & $\circ$ & $\bullet$ & $\bullet$ & $\circ$ & -- & $\circ$ & $\bullet$ & $\bullet$ & $\circ$ & $\circ$ & $\circ$ & -- & $\circ$ & $\circ$ & $\bullet$ & $\bullet$ & $\bullet$ & $\bullet$ & $\bullet$ & $\bullet$ & $\bullet$ & $\circ$ & $\circ$ \\
PnPPotatoToMicrowaveClose & -- & $\circ$ & $\circ$ & $\circ$ & $\bullet$ & $\bullet$ & $\circ$ & $\bullet$ & $\bullet$ & $\bullet$ & $\bullet$ & $\circ$ & $\circ$ & -- & -- & -- & -- & $\circ$ & $\bullet$ & $\bullet$ & $\bullet$ & $\bullet$ & $\bullet$ & $\bullet$ & $\circ$ & $\circ$ \\
PnPMilkToMicrowaveClose & -- & $\circ$ & $\circ$ & $\circ$ & $\bullet$ & $\bullet$ & $\circ$ & $\bullet$ & $\bullet$ & $\circ$ & $\circ$ & $\circ$ & $\circ$ & $\circ$ & -- & -- & -- & $\circ$ & $\circ$ & $\bullet$ & $\bullet$ & $\bullet$ & $\bullet$ & $\bullet$ & $\circ$ & $\circ$ \\
PnPCanToDrawerClose & -- & -- & $\circ$ & $\circ$ & $\bullet$ & $\bullet$ & $\circ$ & $\bullet$ & $\bullet$ & $\circ$ & $\circ$ & $\circ$ & -- & -- & -- & -- & -- & $\circ$ & $\circ$ & $\bullet$ & $\bullet$ & $\bullet$ & $\bullet$ & $\bullet$ & $\circ$ & $\circ$ \\
PnPCupToDrawerClose & -- & -- & $\circ$ & $\circ$ & $\bullet$ & $\bullet$ & $\circ$ & $\bullet$ & $\bullet$ & $\circ$ & $\circ$ & -- & -- & -- & -- & -- & -- & -- & $\circ$ & $\circ$ & $\bullet$ & $\bullet$ & $\bullet$ & $\bullet$ & $\circ$ & $\circ$ \\
PnPWineToCabinetClose & -- & -- & $\circ$ & $\circ$ & $\circ$ & $\circ$ & $\circ$ & -- & $\circ$ & $\circ$ & $\circ$ & $\circ$ & -- & -- & -- & $\circ$ & $\circ$ & $\circ$ & $\circ$ & $\circ$ & $\circ$ & $\bullet$ & $\circ$ & $\circ$ & $\circ$ & $\circ$ \\
\midrule
Scored tasks & 3 & 13 & 23 & 24 & 24 & 24 & 24 & 22 & 24 & 24 & 24 & 23 & 21 & 20 & 18 & 20 & 20 & 23 & 24 & 24 & 24 & 24 & 24 & 24 & 24 & 24 \\
\bottomrule[0.7pt]
\end{tabular}}
\end{table*}

\begin{table*}[t]
\centering
\small
\setlength{\tabcolsep}{5pt}
\caption{\textbf{Inference overhead.} Wall-clock time of one policy call (one observation in, one action chunk out),
measured on a single NVIDIA H200 GPU with each method's official inference settings, over 2 closed-loop episodes
(720 steps each) of PnPCupToDrawerClose after 3 warm-up calls. Timing is the client-side round trip and includes pre-
and post-processing and local (de)serialization, but not simulation. ms / env step = mean / executed actions per call.
Params: policy parameters + frozen modules run on the server per call (FoundationStereo~\cite{wen2025foundationstereo}, 0.37\,B, for GRAM and
SpatialVLA-Qwen3; the Wan2.2~\cite{wan2025wan} VAE, 0.70\,B, for FastWAM and X-WAM). SR refers to the success rate on the official RoboCasa GR1 Tabletop benchmark. }\vspace{-2mm}
\label{tab:supp_latency}
\begin{tabular}{lccccc}
\toprule[0.7pt]
Method & Params (B) & Pred.\,/\,Exec. & Mean (ms) & ms / env step & SR (\%) \\
\midrule
GR00T~\cite{bjorck2025gr00t}-Qwen3 & 5.00 & 16 / 12 & 100.6 & 8.4 & 47.8 \\
$\pi$~\cite{black2024pi_0}-Qwen3 & 5.46 & 16 / 12 & 151.4 & 12.6 & 43.9 \\
FAST~\cite{pertsch2025fast}-Qwen3 & 4.84 & 16 / 12 & 830.6 & 69.2 & 39.0 \\
OFT~\cite{kim2025fine}-Qwen3 & 4.89 & 16 / 12 & 59.9 & 5.0 & 48.8 \\
SpatialVLA~\cite{qu2025spatialvla}-Qwen3 & 5.01 + 0.37 & 16 / 12 & 277.9 & 23.2 & 71.2 \\
GR00T N1.6~\cite{bjorck2025gr00t} & 3.29 & 16 / 8 & 109.0 & 13.6 & 47.6 \\
$\pi_{0.5}$~\cite{intelligence2025pi_} & 3.35 & 16 / 8 & 51.0 & 6.4 & 46.8 \\
FastWAM~\cite{yuan2026fast} & 6.02 + 0.70 & 32 / 10 & 374.5 & 37.5 & 73.3 \\
X-WAM~\cite{guo2026unified} & 6.68 + 0.70 & 32 / 10 & 334.3 & 33.4 & 71.0 \\
DIAL~\cite{chen2026dial} & 5.52 & 16 / 16 & 139.6 & 8.7 & 70.2 \\
\textbf{GRAM (Ours)} & 6.32 + 0.37 & 16 / 16 & 316.4 & 19.8 & 77.0 \\
\bottomrule[0.7pt]
\end{tabular}
\end{table*}

\providecolor{bestyellow}{RGB}{255,229,148}
\providecolor{secondgray}{RGB}{229,229,229}
\providecolor{sectionorange}{RGB}{253,234,212}

\begin{table*}[t]
\centering
\setlength{\tabcolsep}{2.5pt}
\setlength{\aboverulesep}{0.2ex}\setlength{\belowrulesep}{0.3ex}
\caption{\textbf{Success rates (\%) on the single-axis tests of RoboCasa-Geom.} (a), (b) and (c) give the $Z$, $Y$ and $X$ axes. Each offset column gives the success rate averaged over the tasks that pass the feasibility check at that offset, with 10 episodes per task. Interp. and Extrap. average over the interpolation and extrapolation test cases, labeled per task as in Tab.~\ref{tab:supp_labels}. The offset 0 in (a) is the nominal scene, which counts as interpolation. Avg. averages over all test cases of the category. In the \#tasks row, each offset column gives the number of tasks evaluated at that offset. The entries marked with $^\dagger$ under Interp., Extrap. and Avg. instead give the number of test cases that each average is taken over, where a test case is one task at one offset. For example, the Avg. of (a) is taken over 255 test cases, the sum of the numbers of tasks at its 11 offsets, which split into 154 interpolation and 101 extrapolation test cases. All offsets are in cm.}\vspace{-2mm}
\label{tab:supp_axis_single}
\footnotesize%
\begin{tabular}{l*{11}{c}|ccc}
\toprule[0.7pt]
 & \multicolumn{14}{c}{(a) $Z$ axis} \\
\cmidrule(lr){2-15}
$Z$ & $-$12 & $-$10 & $-$8 & $-$6 & $-$4 & $-$2 & 0 & +2 & +4 & +6 & +8 & Interp. & Extrap. & Avg. \\
\midrule
\rowcolor{sectionorange}\#tasks & 20 & 20 & 23 & 24 & 24 & 24 & 24 & 24 & 24 & 24 & 24 & 154$^\dagger$ & 101$^\dagger$ & 255$^\dagger$ \\
GR00T~\cite{bjorck2025gr00t}-Qwen3 & 28.0 & 40.5 & 50.0 & 55.0 & 66.2 & 65.0 & 61.7 & 65.8 & 63.3 & 55.0 & 45.8 & 64.3 & 40.5 & 54.9 \\
$\pi$~\cite{black2024pi_0}-Qwen3 & 24.0 & 34.5 & 48.7 & 63.8 & 65.4 & 67.9 & 71.2 & 62.5 & 63.3 & 55.0 & 48.7 & 65.5 & 41.2 & 55.8 \\
FAST~\cite{pertsch2025fast}-Qwen3 & 38.0 & 50.5 & 58.3 & 59.2 & 61.2 & 67.9 & 65.4 & 65.8 & 60.0 & 56.7 & 42.5 & 66.4 & 43.4 & 57.3 \\
OFT~\cite{kim2025fine}-Qwen3 & 5.0 & 16.5 & 28.7 & 40.4 & 47.5 & 52.1 & 53.8 & 57.1 & 52.9 & 41.7 & 33.3 & 49.5 & 25.2 & 39.9 \\
SpatialVLA~\cite{qu2025spatialvla}-Qwen3 & 31.0 & 52.0 & 56.1 & \cellcolor{secondgray}\underline{67.1} & 66.7 & 66.3 & 70.8 & 66.3 & 66.3 & 59.2 & 45.8 & 68.6 & 45.3 & 59.4 \\
GR00T N1.6~\cite{bjorck2025gr00t} & 20.5 & 31.0 & 32.6 & 37.5 & 44.2 & 50.8 & 51.7 & 50.8 & 49.2 & 41.7 & 33.3 & 48.1 & 29.7 & 40.8 \\
$\pi_{0.5}$~\cite{intelligence2025pi_} & 16.0 & 37.0 & 43.9 & 47.1 & 51.2 & 49.2 & 50.4 & 49.2 & 40.4 & 34.2 & 29.2 & 49.8 & 27.9 & 41.1 \\
FastWAM~\cite{yuan2026fast} & 24.0 & 45.5 & 55.2 & 63.8 & 67.5 & 70.4 & 71.3 & \cellcolor{secondgray}\underline{74.6} & \cellcolor{secondgray}\underline{69.6} & 61.7 & \cellcolor{secondgray}\underline{51.7} & \cellcolor{secondgray}\underline{69.9} & 45.7 & 60.4 \\
X-WAM~\cite{guo2026unified} & \cellcolor{secondgray}\underline{39.0} & \cellcolor{secondgray}\underline{53.5} & \cellcolor{secondgray}\underline{60.9} & 61.7 & \cellcolor{secondgray}\underline{71.7} & 70.8 & 70.8 & 67.9 & 62.9 & \cellcolor{secondgray}\underline{63.3} & 50.4 & 68.8 & \cellcolor{secondgray}\underline{50.7} & \cellcolor{secondgray}\underline{61.6} \\
DIAL~\cite{chen2026dial} & 25.5 & 38.5 & 52.6 & 52.5 & 63.3 & \cellcolor{secondgray}\underline{71.7} & \cellcolor{secondgray}\underline{72.9} & 73.8 & \cellcolor{secondgray}\underline{69.6} & 61.3 & 47.9 & 67.5 & 43.6 & 58.0 \\
\textbf{GRAM (Ours)} & \cellcolor{bestyellow}\textbf{57.5} & \cellcolor{bestyellow}\textbf{73.5} & \cellcolor{bestyellow}\textbf{72.6} & \cellcolor{bestyellow}\textbf{71.2} & \cellcolor{bestyellow}\textbf{77.5} & \cellcolor{bestyellow}\textbf{78.3} & \cellcolor{bestyellow}\textbf{78.3} & \cellcolor{bestyellow}\textbf{79.2} & \cellcolor{bestyellow}\textbf{71.3} & \cellcolor{bestyellow}\textbf{65.8} & \cellcolor{bestyellow}\textbf{54.6} & \cellcolor{bestyellow}\textbf{78.5} & \cellcolor{bestyellow}\textbf{59.7} & \cellcolor{bestyellow}\textbf{71.1} \\
\bottomrule[0.7pt]
\end{tabular}
\par\vspace{3mm}
\begin{tabular}{l*{8}{c}|ccc}
\toprule[0.7pt]
 & \multicolumn{11}{c}{(b) $Y$ axis} \\
\cmidrule(lr){2-12}
$Y$ & $-$5 & $-$2.5 & +2.5 & +5 & +7.5 & +10 & +12.5 & +15 & Interp. & Extrap. & Avg. \\
\midrule
\rowcolor{sectionorange}\#tasks & 22 & 24 & 24 & 24 & 23 & 21 & 20 & 18 & 84$^\dagger$ & 92$^\dagger$ & 176$^\dagger$ \\
GR00T~\cite{bjorck2025gr00t}-Qwen3 & 59.5 & 61.7 & 63.7 & 64.6 & 57.0 & 50.5 & 40.0 & 28.9 & 64.6 & 44.9 & 54.3 \\
$\pi$~\cite{black2024pi_0}-Qwen3 & 68.2 & 65.4 & \cellcolor{secondgray}\underline{72.1} & 70.4 & 60.9 & 56.7 & 48.5 & 35.0 & 69.6 & 52.5 & 60.7 \\
FAST~\cite{pertsch2025fast}-Qwen3 & 62.3 & 62.9 & 64.2 & 57.5 & 52.6 & 55.7 & 45.5 & 33.9 & 65.4 & 45.8 & 55.1 \\
OFT~\cite{kim2025fine}-Qwen3 & 44.5 & 47.9 & 52.5 & 52.1 & 46.5 & 33.8 & 19.5 & 16.1 & 51.9 & 29.8 & 40.3 \\
SpatialVLA~\cite{qu2025spatialvla}-Qwen3 & 58.2 & 68.3 & 69.6 & \cellcolor{secondgray}\underline{70.8} & 64.8 & 58.6 & 49.0 & 32.2 & 67.6 & 53.2 & 60.1 \\
GR00T N1.6~\cite{bjorck2025gr00t} & 49.1 & 46.7 & 51.7 & 43.3 & 44.3 & 33.8 & 26.5 & 18.9 & 50.1 & 31.2 & 40.2 \\
$\pi_{0.5}$~\cite{intelligence2025pi_} & 41.8 & 46.7 & 45.4 & 49.6 & 48.3 & 37.6 & 26.0 & 16.1 & 48.2 & 32.4 & 39.9 \\
FastWAM~\cite{yuan2026fast} & 63.6 & 69.2 & 71.3 & 61.7 & 63.5 & 54.3 & 44.5 & 35.0 & 68.5 & 50.2 & 58.9 \\
X-WAM~\cite{guo2026unified} & \cellcolor{bestyellow}\textbf{70.9} & 71.2 & \cellcolor{bestyellow}\textbf{72.5} & 70.0 & 57.4 & 55.7 & 46.5 & 36.7 & \cellcolor{secondgray}\underline{73.5} & 50.0 & \cellcolor{secondgray}\underline{61.2} \\
DIAL~\cite{chen2026dial} & \cellcolor{secondgray}\underline{69.5} & \cellcolor{bestyellow}\textbf{75.4} & 64.2 & \cellcolor{bestyellow}\textbf{72.1} & \cellcolor{bestyellow}\textbf{70.4} & \cellcolor{secondgray}\underline{64.3} & \cellcolor{bestyellow}\textbf{56.5} & \cellcolor{secondgray}\underline{43.9} & 72.4 & \cellcolor{bestyellow}\textbf{58.9} & \cellcolor{bestyellow}\textbf{65.3} \\
\textbf{GRAM (Ours)} & 67.7 & \cellcolor{secondgray}\underline{74.2} & 70.8 & 69.2 & \cellcolor{secondgray}\underline{66.5} & \cellcolor{bestyellow}\textbf{65.7} & \cellcolor{secondgray}\underline{55.0} & \cellcolor{bestyellow}\textbf{47.2} & \cellcolor{bestyellow}\textbf{74.2} & \cellcolor{secondgray}\underline{57.2} & \cellcolor{bestyellow}\textbf{65.3} \\
\bottomrule[0.7pt]
\end{tabular}
\par\vspace{3mm}
\begin{tabular}{l*{7}{c}|ccc}
\toprule[0.7pt]
 & \multicolumn{10}{c}{(c) $X$ axis} \\
\cmidrule(lr){2-11}
$X$ & $-$25 & $-$20 & $-$15 & $-$10 & $-$5 & +5 & +10 & Interp. & Extrap. & Avg. \\
\midrule
\rowcolor{sectionorange}\#tasks & 3 & 13 & 23 & 24 & 24 & 24 & 24 & 46$^\dagger$ & 89$^\dagger$ & 135$^\dagger$ \\
GR00T~\cite{bjorck2025gr00t}-Qwen3 & 16.7 & 27.7 & 29.6 & 42.5 & 62.1 & 62.9 & 42.1 & 62.2 & 36.6 & 45.3 \\
$\pi$~\cite{black2024pi_0}-Qwen3 & 16.7 & 26.9 & 38.7 & 52.5 & 65.4 & 63.8 & 50.4 & 65.7 & 43.1 & 50.8 \\
FAST~\cite{pertsch2025fast}-Qwen3 & 20.0 & 26.2 & 37.8 & 50.8 & 61.2 & 61.3 & 53.3 & 62.6 & 43.0 & 49.7 \\
OFT~\cite{kim2025fine}-Qwen3 & 13.3 & 15.4 & 23.0 & 27.9 & 45.0 & 43.3 & 27.1 & 45.7 & 23.7 & 31.2 \\
SpatialVLA~\cite{qu2025spatialvla}-Qwen3 & \cellcolor{secondgray}\underline{26.7} & 22.3 & 33.0 & 45.8 & 65.0 & 60.4 & 46.7 & 63.7 & 38.5 & 47.1 \\
GR00T N1.6~\cite{bjorck2025gr00t} & 16.7 & 22.3 & 26.5 & 45.4 & 48.8 & 44.2 & 24.6 & 48.3 & 29.7 & 36.0 \\
$\pi_{0.5}$~\cite{intelligence2025pi_} & 6.7 & 9.2 & 13.5 & 26.2 & 39.2 & 34.2 & 18.3 & 37.6 & 17.4 & 24.3 \\
FastWAM~\cite{yuan2026fast} & 16.7 & 27.7 & 36.1 & 55.0 & 65.0 & 69.6 & 60.0 & 67.8 & 46.2 & 53.6 \\
X-WAM~\cite{guo2026unified} & 20.0 & \cellcolor{secondgray}\underline{35.4} & 45.7 & 58.8 & \cellcolor{secondgray}\underline{72.9} & 71.2 & 57.9 & 73.5 & 50.0 & 58.0 \\
DIAL~\cite{chen2026dial} & 20.0 & 34.6 & \cellcolor{bestyellow}\textbf{48.3} & \cellcolor{secondgray}\underline{60.8} & \cellcolor{secondgray}\underline{72.9} & \cellcolor{secondgray}\underline{75.0} & \cellcolor{secondgray}\underline{60.8} & \cellcolor{secondgray}\underline{75.0} & \cellcolor{secondgray}\underline{52.1} & \cellcolor{secondgray}\underline{59.9} \\
\textbf{GRAM (Ours)} & \cellcolor{bestyellow}\textbf{30.0} & \cellcolor{bestyellow}\textbf{37.7} & \cellcolor{secondgray}\underline{46.1} & \cellcolor{bestyellow}\textbf{62.5} & \cellcolor{bestyellow}\textbf{75.0} & \cellcolor{bestyellow}\textbf{76.7} & \cellcolor{bestyellow}\textbf{62.5} & \cellcolor{bestyellow}\textbf{77.0} & \cellcolor{bestyellow}\textbf{53.3} & \cellcolor{bestyellow}\textbf{61.3} \\
\bottomrule[0.7pt]
\end{tabular}
\end{table*}

\begin{table*}[t]
\centering
\setlength{\tabcolsep}{2.5pt}
\setlength{\aboverulesep}{0.2ex}\setlength{\belowrulesep}{0.3ex}
\caption{\textbf{Success rates (\%) on the combinatorial tests of RoboCasa-Geom.} (a), (b) and (c) give the $Z\times X$, $Z\times Y$ and $Y\times X$ combinations. Each column is one pair of offsets and gives the success rate averaged over the tasks that pass the feasibility check at that pair, with 10 episodes per task. The upper and lower header rows of each combination give the offsets of its first and second axes, respectively. Avg. averages over all test cases of the category. In the \#tasks row, each offset column gives the number of tasks evaluated at that offset. The entries marked with $^\dagger$ under Avg. instead give the number of test cases that each average is taken over, where a test case is one task at one offset. For example, the Avg. of (a) is taken over 373 test cases, the sum of the numbers of tasks at its 16 offset pairs. All offsets are in cm.}\vspace{-2mm}
\label{tab:supp_axis_combo}
\footnotesize%
\begin{tabular}{l*{16}{c}|c}
\toprule[0.7pt]
 & \multicolumn{17}{c}{(a) $Z\times X$} \\
\cmidrule(lr){2-18}
$Z$ & $-$8 & $-$8 & $-$8 & $-$8 & $-$4 & $-$4 & $-$4 & $-$4 & +4 & +4 & +4 & +4 & +8 & +8 & +8 & +8 & \multirow{2}{*}{Avg.} \\
$X$ & $-$10 & $-$5 & +5 & +10 & $-$10 & $-$5 & +5 & +10 & $-$10 & $-$5 & +5 & +10 & $-$10 & $-$5 & +5 & +10 &  \\
\midrule
\rowcolor{sectionorange}\#tasks & 21 & 23 & 23 & 20 & 24 & 24 & 24 & 24 & 24 & 24 & 24 & 24 & 22 & 24 & 24 & 24 & 373$^\dagger$ \\
GR00T~\cite{bjorck2025gr00t}-Qwen3 & 16.2 & 30.0 & 40.9 & 28.0 & 27.1 & 47.5 & 52.5 & 36.2 & 42.9 & 55.4 & 57.1 & 37.1 & 31.4 & 43.8 & 44.2 & 32.5 & 39.3 \\
$\pi$~\cite{black2024pi_0}-Qwen3 & 23.3 & 40.9 & 40.4 & 34.0 & 39.2 & 62.1 & 55.8 & 42.9 & 43.7 & 57.5 & 57.9 & 44.2 & 35.9 & 42.1 & 49.6 & 35.4 & 44.4 \\
FAST~\cite{pertsch2025fast}-Qwen3 & 31.0 & 51.3 & 54.3 & 45.5 & 44.6 & 55.4 & 63.3 & \cellcolor{secondgray}\underline{52.1} & 48.8 & 52.9 & 53.7 & 42.1 & 28.2 & 41.2 & 35.0 & 24.2 & 45.4 \\
OFT~\cite{kim2025fine}-Qwen3 & 1.9 & 9.6 & 16.1 & 7.0 & 15.0 & 22.1 & 37.5 & 19.6 & 32.1 & 40.8 & 42.9 & 24.6 & 22.7 & 30.4 & 28.8 & 15.4 & 23.3 \\
SpatialVLA~\cite{qu2025spatialvla}-Qwen3 & \cellcolor{secondgray}\underline{43.3} & 53.5 & 54.3 & \cellcolor{secondgray}\underline{56.5} & 47.5 & 60.0 & 63.8 & 46.2 & 45.0 & \cellcolor{secondgray}\underline{62.1} & 58.3 & 42.9 & 32.7 & 35.8 & 41.2 & 31.7 & 48.4 \\
GR00T N1.6~\cite{bjorck2025gr00t} & 23.3 & 29.6 & 25.7 & 19.5 & 29.2 & 41.2 & 37.9 & 22.5 & 40.0 & 45.8 & 44.2 & 27.9 & 18.6 & 37.1 & 37.9 & 24.2 & 31.8 \\
$\pi_{0.5}$~\cite{intelligence2025pi_} & 24.8 & 37.4 & 31.7 & 17.5 & 27.1 & 44.2 & 37.5 & 21.2 & 21.7 & 32.1 & 34.2 & 16.3 & 17.3 & 23.7 & 24.6 & 12.1 & 26.6 \\
FastWAM~\cite{yuan2026fast} & 17.6 & 38.3 & 37.0 & 24.5 & 27.9 & 60.0 & 65.0 & 41.2 & 52.1 & 57.1 & 63.3 & 54.2 & 39.5 & 44.2 & 50.8 & 37.5 & 44.9 \\
X-WAM~\cite{guo2026unified} & 25.7 & \cellcolor{secondgray}\underline{54.3} & \cellcolor{secondgray}\underline{54.8} & 37.5 & 48.3 & \cellcolor{secondgray}\underline{63.3} & 64.2 & 50.0 & \cellcolor{secondgray}\underline{52.9} & 59.6 & 59.2 & 52.5 & \cellcolor{secondgray}\underline{42.3} & \cellcolor{secondgray}\underline{47.1} & \cellcolor{secondgray}\underline{51.2} & 41.2 & \cellcolor{secondgray}\underline{50.6} \\
DIAL~\cite{chen2026dial} & 36.2 & 46.1 & 39.6 & 42.0 & \cellcolor{secondgray}\underline{50.0} & 62.9 & \cellcolor{secondgray}\underline{65.4} & 47.5 & 52.1 & \cellcolor{bestyellow}\textbf{63.3} & \cellcolor{secondgray}\underline{65.8} & \cellcolor{secondgray}\underline{55.8} & 33.2 & 44.2 & 47.9 & \cellcolor{secondgray}\underline{43.7} & 50.1 \\
\textbf{GRAM (Ours)} & \cellcolor{bestyellow}\textbf{61.0} & \cellcolor{bestyellow}\textbf{62.6} & \cellcolor{bestyellow}\textbf{67.8} & \cellcolor{bestyellow}\textbf{66.5} & \cellcolor{bestyellow}\textbf{61.7} & \cellcolor{bestyellow}\textbf{69.6} & \cellcolor{bestyellow}\textbf{72.1} & \cellcolor{bestyellow}\textbf{61.7} & \cellcolor{bestyellow}\textbf{59.6} & 60.8 & \cellcolor{bestyellow}\textbf{67.9} & \cellcolor{bestyellow}\textbf{59.2} & \cellcolor{bestyellow}\textbf{47.7} & \cellcolor{bestyellow}\textbf{53.8} & \cellcolor{bestyellow}\textbf{59.2} & \cellcolor{bestyellow}\textbf{47.1} & \cellcolor{bestyellow}\textbf{61.1} \\
\bottomrule[0.7pt]
\end{tabular}
\par\vspace{3mm}
\begin{tabular}{l*{8}{c}|c|*{8}{c}|c}
\toprule[0.7pt]
 & \multicolumn{9}{c|}{(b) $Z\times Y$} & \multicolumn{9}{c}{(c) $Y\times X$} \\
\cmidrule(lr){2-10} \cmidrule(lr){11-19}
 & $-$8 & $-$8 & $-$4 & $-$4 & +4 & +4 & +8 & +8 & \multirow{2}{*}{Avg.} & +5 & +5 & +5 & +5 & +10 & +10 & +10 & +10 & \multirow{2}{*}{Avg.} \\
 & +5 & +10 & +5 & +10 & +5 & +10 & +5 & +10 &  & $-$10 & $-$5 & +5 & +10 & $-$10 & $-$5 & +5 & +10 &  \\
\midrule
\rowcolor{sectionorange}\#tasks & 19 & 18 & 22 & 19 & 24 & 22 & 24 & 23 & 171$^\dagger$ & 23 & 24 & 24 & 23 & 21 & 21 & 20 & 19 & 175$^\dagger$ \\
GR00T~\cite{bjorck2025gr00t}-Qwen3 & 38.9 & 19.4 & 54.5 & 41.1 & 66.7 & 50.9 & 53.7 & 38.3 & 46.5 & 40.4 & 52.1 & 58.8 & 37.4 & 32.4 & 43.3 & 50.5 & 36.8 & 44.3 \\
$\pi$~\cite{black2024pi_0}-Qwen3 & 41.1 & 18.3 & 59.1 & 47.9 & 63.3 & \cellcolor{bestyellow}\textbf{64.1} & 53.7 & 46.5 & 50.4 & 52.2 & 67.1 & 65.8 & 52.6 & 49.0 & 48.6 & \cellcolor{secondgray}\underline{59.0} & 45.8 & 55.4 \\
FAST~\cite{pertsch2025fast}-Qwen3 & 57.9 & 27.8 & 61.4 & 50.0 & 59.6 & 50.0 & 44.2 & 40.4 & 49.2 & 47.4 & 52.5 & 57.5 & 48.3 & 45.2 & 51.9 & 51.0 & 43.2 & 49.8 \\
OFT~\cite{kim2025fine}-Qwen3 & 27.4 & 11.1 & 32.3 & 18.4 & 43.7 & 36.4 & 36.2 & 26.1 & 29.8 & 23.5 & 40.4 & 47.5 & 28.3 & 20.5 & 28.1 & 35.0 & 23.7 & 31.3 \\
SpatialVLA~\cite{qu2025spatialvla}-Qwen3 & \cellcolor{secondgray}\underline{58.4} & \cellcolor{secondgray}\underline{41.1} & \cellcolor{secondgray}\underline{66.8} & \cellcolor{secondgray}\underline{53.2} & 60.8 & 55.9 & 47.9 & 37.4 & \cellcolor{secondgray}\underline{52.8} & 47.8 & 61.7 & 61.2 & 45.2 & 41.4 & 49.5 & 49.0 & 38.9 & 49.8 \\
GR00T N1.6~\cite{bjorck2025gr00t} & 26.3 & 9.4 & 40.0 & 18.9 & 49.2 & 41.8 & 37.1 & 38.3 & 33.8 & 37.0 & 45.0 & 42.5 & 33.0 & 27.1 & 37.1 & 32.0 & 16.8 & 34.4 \\
$\pi_{0.5}$~\cite{intelligence2025pi_} & 43.2 & 21.1 & 50.0 & 39.5 & 47.9 & 30.0 & 29.2 & 20.4 & 35.3 & 26.1 & 44.6 & 37.1 & 20.9 & 24.3 & 39.5 & 30.0 & 12.1 & 29.8 \\
FastWAM~\cite{yuan2026fast} & 43.7 & 20.6 & 54.1 & 50.5 & \cellcolor{secondgray}\underline{67.1} & 59.1 & \cellcolor{bestyellow}\textbf{60.8} & 47.8 & 51.6 & 49.1 & 62.5 & 65.0 & 54.8 & 38.1 & 50.0 & 58.0 & \cellcolor{secondgray}\underline{50.5} & 53.8 \\
X-WAM~\cite{guo2026unified} & 46.8 & 21.1 & 59.5 & 44.2 & 65.0 & 60.5 & \cellcolor{secondgray}\underline{54.6} & 47.8 & 51.0 & 54.3 & 61.7 & 62.9 & \cellcolor{secondgray}\underline{56.5} & 46.7 & 52.4 & 56.5 & 46.3 & 55.0 \\
DIAL~\cite{chen2026dial} & 27.9 & 12.8 & 56.4 & 41.6 & 65.4 & 60.5 & 53.3 & \cellcolor{bestyellow}\textbf{49.6} & 47.4 & \cellcolor{bestyellow}\textbf{60.9} & \cellcolor{bestyellow}\textbf{70.8} & \cellcolor{bestyellow}\textbf{71.3} & 55.2 & \cellcolor{secondgray}\underline{52.4} & \cellcolor{secondgray}\underline{55.7} & \cellcolor{bestyellow}\textbf{62.5} & 48.4 & \cellcolor{secondgray}\underline{60.1} \\
\textbf{GRAM (Ours)} & \cellcolor{bestyellow}\textbf{65.3} & \cellcolor{bestyellow}\textbf{47.2} & \cellcolor{bestyellow}\textbf{74.1} & \cellcolor{bestyellow}\textbf{65.8} & \cellcolor{bestyellow}\textbf{71.7} & \cellcolor{secondgray}\underline{62.7} & \cellcolor{bestyellow}\textbf{60.8} & \cellcolor{secondgray}\underline{48.3} & \cellcolor{bestyellow}\textbf{62.2} & \cellcolor{secondgray}\underline{58.7} & \cellcolor{secondgray}\underline{69.2} & \cellcolor{secondgray}\underline{68.3} & \cellcolor{bestyellow}\textbf{60.0} & \cellcolor{bestyellow}\textbf{54.3} & \cellcolor{bestyellow}\textbf{57.1} & \cellcolor{bestyellow}\textbf{62.5} & \cellcolor{bestyellow}\textbf{56.3} & \cellcolor{bestyellow}\textbf{61.1} \\
\bottomrule[0.7pt]
\end{tabular}
\end{table*}

\begin{table*}[t]
\centering
\setlength{\tabcolsep}{2.5pt}
\setlength{\aboverulesep}{0.2ex}\setlength{\belowrulesep}{0.3ex}
\caption{\textbf{Success rates (\%) on the relational tests of RoboCasa-Geom.} (a) and (b) give the depth and lateral configurations. Each column is one pair of offsets of the object and the placement target and gives the success rate averaged over the 18 Pick-and-Place tasks, with 10 episodes per task. The upper and lower header rows give the offsets of the object and the target, respectively. Avg. averages over all test cases of the category. In the \#tasks row, each offset column gives the number of tasks evaluated at that offset. The entries marked with $^\dagger$ under Avg. instead give the number of test cases that each average is taken over, where a test case is one task at one offset. For example, the Avg. of (a) is taken over 144 test cases, the sum of the numbers of tasks at its 8 offset pairs. All offsets are in cm.}\vspace{-2mm}
\label{tab:supp_axis_rel}
\footnotesize%
\begin{tabular}{l*{8}{c}|c|*{8}{c}|c}
\toprule[0.7pt]
 & \multicolumn{9}{c|}{(a) Depth ($Y$)} & \multicolumn{9}{c}{(b) Lateral ($X$)} \\
\cmidrule(lr){2-10} \cmidrule(lr){11-19}
Object & 0 & 0 & +5 & +5 & +5 & +10 & +10 & +10 & \multirow{2}{*}{Avg.} & $-$10 & $-$10 & $-$10 & $-$5 & $-$5 & $-$5 & 0 & 0 & \multirow{2}{*}{Avg.} \\
Target & +5 & +10 & 0 & +5 & +10 & 0 & +5 & +10 &  & $-$10 & $-$5 & 0 & $-$10 & $-$5 & 0 & $-$10 & $-$5 &  \\
\midrule
\rowcolor{sectionorange}\#tasks & 18 & 18 & 18 & 18 & 18 & 18 & 18 & 18 & 144$^\dagger$ & 18 & 18 & 18 & 18 & 18 & 18 & 18 & 18 & 144$^\dagger$ \\
GR00T~\cite{bjorck2025gr00t}-Qwen3 & 74.4 & 67.2 & 71.7 & 67.2 & 68.9 & 60.0 & 48.3 & 61.1 & 64.9 & 55.0 & 57.2 & 62.8 & 57.2 & 63.9 & 63.3 & 57.2 & 67.2 & 60.5 \\
$\pi$~\cite{black2024pi_0}-Qwen3 & 68.9 & 73.9 & 68.3 & 76.1 & 72.8 & 60.0 & 61.7 & 58.9 & 67.6 & 62.8 & 62.8 & 61.7 & 61.1 & 66.1 & 66.1 & 63.9 & 69.4 & 64.2 \\
FAST~\cite{pertsch2025fast}-Qwen3 & 73.9 & 71.7 & 69.4 & 68.3 & 69.4 & 59.4 & 64.4 & 57.2 & 66.7 & 57.8 & 58.9 & 67.2 & 61.1 & 69.4 & 63.3 & 57.8 & 68.3 & 63.0 \\
OFT~\cite{kim2025fine}-Qwen3 & 51.7 & 54.4 & 62.2 & 56.1 & 52.8 & 38.9 & 39.4 & 37.2 & 49.1 & 43.9 & 53.3 & 51.7 & 42.2 & 59.4 & 52.2 & 41.1 & 50.0 & 49.2 \\
SpatialVLA~\cite{qu2025spatialvla}-Qwen3 & \cellcolor{secondgray}\underline{75.0} & 72.2 & 70.6 & 76.7 & 70.0 & 59.4 & 64.4 & 66.7 & 69.4 & 58.9 & 66.1 & 63.3 & 62.2 & 66.7 & 70.0 & 58.9 & 63.3 & 63.7 \\
GR00T N1.6~\cite{bjorck2025gr00t} & 52.8 & 53.3 & 58.3 & 55.0 & 47.8 & 45.6 & 51.7 & 41.7 & 50.8 & 47.8 & 57.2 & 51.7 & 43.9 & 53.9 & 51.7 & 42.8 & 45.6 & 49.3 \\
$\pi_{0.5}$~\cite{intelligence2025pi_} & 52.8 & 49.4 & 60.0 & 55.0 & 50.0 & 50.6 & 45.6 & 40.0 & 50.4 & 37.2 & 48.3 & 43.9 & 42.2 & 47.2 & 47.8 & 39.4 & 53.3 & 44.9 \\
FastWAM~\cite{yuan2026fast} & 72.2 & 73.9 & 73.3 & 77.2 & 72.8 & 63.3 & 61.7 & 60.6 & 69.4 & 57.8 & 61.7 & \cellcolor{secondgray}\underline{71.1} & 62.8 & 73.9 & \cellcolor{secondgray}\underline{74.4} & 66.1 & 67.8 & 66.9 \\
X-WAM~\cite{guo2026unified} & \cellcolor{secondgray}\underline{75.0} & 75.0 & 76.7 & 76.7 & 72.8 & 65.6 & 66.7 & 65.0 & 71.7 & 64.4 & 66.1 & 70.0 & 62.2 & 75.6 & 69.4 & \cellcolor{bestyellow}\textbf{71.7} & 66.1 & 68.2 \\
DIAL~\cite{chen2026dial} & \cellcolor{bestyellow}\textbf{76.1} & \cellcolor{secondgray}\underline{78.3} & \cellcolor{bestyellow}\textbf{80.6} & \cellcolor{secondgray}\underline{78.3} & \cellcolor{secondgray}\underline{73.3} & \cellcolor{secondgray}\underline{71.1} & \cellcolor{secondgray}\underline{71.7} & \cellcolor{secondgray}\underline{67.8} & \cellcolor{secondgray}\underline{74.7} & \cellcolor{secondgray}\underline{67.2} & \cellcolor{secondgray}\underline{67.2} & 65.0 & \cellcolor{secondgray}\underline{67.2} & \cellcolor{bestyellow}\textbf{78.3} & 73.9 & 68.9 & \cellcolor{secondgray}\underline{71.1} & \cellcolor{secondgray}\underline{69.9} \\
\textbf{GRAM (Ours)} & \cellcolor{bestyellow}\textbf{76.1} & \cellcolor{bestyellow}\textbf{80.0} & \cellcolor{secondgray}\underline{77.2} & \cellcolor{bestyellow}\textbf{83.9} & \cellcolor{bestyellow}\textbf{77.2} & \cellcolor{bestyellow}\textbf{76.7} & \cellcolor{bestyellow}\textbf{73.9} & \cellcolor{bestyellow}\textbf{71.7} & \cellcolor{bestyellow}\textbf{77.1} & \cellcolor{bestyellow}\textbf{73.9} & \cellcolor{bestyellow}\textbf{71.7} & \cellcolor{bestyellow}\textbf{71.7} & \cellcolor{bestyellow}\textbf{71.1} & \cellcolor{secondgray}\underline{76.7} & \cellcolor{bestyellow}\textbf{76.1} & \cellcolor{secondgray}\underline{69.4} & \cellcolor{bestyellow}\textbf{76.7} & \cellcolor{bestyellow}\textbf{73.4} \\
\bottomrule[0.7pt]
\end{tabular}
\end{table*}

\end{document}